\documentclass[10pt]{article}

\usepackage[T1]{fontenc}
\usepackage[utf8]{inputenc}
\usepackage[letterpaper,
  textwidth=6.35in,
  textheight=9.05in,
  top=0.95in,
  headheight=20pt,
  headsep=20pt,
  footskip=28pt]{geometry}

\usepackage{XCharter}
\usepackage[xcharter,vvarbb]{newtxmath}
\usepackage[scaled=0.94]{cabin}
\usepackage{microtype}
\usepackage[skip=6.5pt,indent=0pt]{parskip}
\usepackage{xcolor}
\usepackage{colortbl}
\definecolor{ink}{HTML}{1C2B33}
\definecolor{accent}{HTML}{1D4E89}
\definecolor{muted}{HTML}{64748B}
\definecolor{cardbg}{HTML}{F1F4F7}
\definecolor{cardborder}{HTML}{DCE4EE}
\definecolor{rowhl}{HTML}{EDF4FA}
\definecolor{rulecol}{HTML}{CBD5E1}

\usepackage{graphicx}
\usepackage{amsmath}
\usepackage{booktabs}
\usepackage{tabularx}
\usepackage{multirow}
\usepackage{array}
\usepackage{algorithm}
\usepackage{algorithmic}
\usepackage{placeins}
\usepackage{enumitem}
\setlist[itemize]{leftmargin=1.4em,itemsep=3pt,topsep=3pt}
\usepackage[most]{tcolorbox}
\usepackage[font=small,labelfont={sf,bf,color=ink},textfont={color=ink!90},labelsep=period]{caption}

\usepackage{titlesec}
\titleformat{\section}{\sffamily\large\bfseries\color{ink}}{\color{accent}\thesection}{0.65em}{}
\titleformat{\subsection}{\sffamily\normalsize\bfseries\color{ink}}{\color{accent}\thesubsection}{0.55em}{}
\titleformat{\paragraph}[runin]{\sffamily\normalsize\bfseries\color{ink}}{}{0pt}{}
\titlespacing*{\section}{0pt}{1.35em plus 0.2em minus 0.1em}{0.45em}
\titlespacing*{\subsection}{0pt}{1.0em plus 0.15em minus 0.1em}{0.3em}
\titlespacing*{\paragraph}{0pt}{0.6em plus 0.1em minus 0.05em}{0.7em}

\usepackage{fancyhdr}
\renewcommand{\headrulewidth}{0.4pt}
\renewcommand{\headrule}{\hbox to\headwidth{\color{rulecol}\leaders\hrule height \headrulewidth\hfill}}

\fancypagestyle{firstpage}{
  \fancyhf{}
  \fancyfoot[C]{\footnotesize\sffamily\color{muted}\thepage}
  \renewcommand{\headrulewidth}{0pt}
  \renewcommand{\headrule}{}
}

\usepackage[numbers,sort&compress]{natbib}
\usepackage[
  colorlinks=true,
  linkcolor=accent,
  citecolor=accent,
  urlcolor=accent,
  pdftitle={CyclePair-EF: Cardiac Cycle-Aware Prototype Reasoning over Ventricular Volume Changes for Left Ventricular Ejection Fraction Estimation},
  pdfauthor={Yinhao Wu, Chu Chen, Sheng Zhou, Haiqing Li, Jian Xu, Hehuan Ma, Junzhou Huang}
]{hyperref}

\begin{document}
\thispagestyle{firstpage}

\begin{tcolorbox}[
  enhanced,
  frame hidden,
  colback=cardbg,
  arc=10pt,
  left=18pt,
  right=18pt,
  top=18pt,
  bottom=16pt,
  before skip=0pt,
  after skip=18pt,
  grow to left by=2pt,
  grow to right by=2pt
]
  \setlength{\parindent}{0pt}
  {\sffamily\fontsize{17.5}{22.5}\selectfont\bfseries\color{ink}\raggedright
    CyclePair-EF: Cardiac Cycle-Aware Prototype Reasoning over Ventricular Volume Changes for Left Ventricular Ejection Fraction Estimation\par}
  \vspace{10pt}
  {\sffamily\normalsize\color{ink}
    \textbf{Yinhao Wu}\textsuperscript{1},\enspace
    \textbf{Chu Chen}\textsuperscript{2},\enspace
    \textbf{Sheng Zhou}\textsuperscript{3,*},\enspace
    \textbf{Haiqing Li}\textsuperscript{1},\enspace
    \textbf{Jian Xu}\textsuperscript{1},\enspace
    \textbf{Hehuan Ma}\textsuperscript{1},\enspace
    \textbf{Junzhou Huang}\textsuperscript{1,*}\par}
  \vspace{4pt}
  {\sffamily\small\color{muted}
    \textsuperscript{1}The University of Texas at Arlington \quad
    \textsuperscript{2}University of Cambridge \quad
    \textsuperscript{3}King Abdullah University of Science and Technology\par}
  \vspace{2pt}
  {\sffamily\footnotesize\color{muted}\textsuperscript{*}Corresponding authors.\par}
  \vspace{12pt}
  {\small\color{ink!92} Left ventricular ejection fraction (LVEF) is determined by the relative reduction in ventricular volume from end diastole to end systole, requiring both coherent cardiac-cycle evidence and accurate modeling of ventricular volume change. 
Existing video-based methods commonly predict LVEF directly from fixed-length clips, while unanchored sampling may inadequately capture the contraction--relaxation process and scalar regression provides limited support for scale-aware case comparison.
To address these limitations, we propose \textbf{CyclePair-EF}, which estimates LVEF over residual-volume ratios by combining Cardiac Cycle View Construction (CCVC) and Ventricular Volume-Conditioned Prototype Pair Regression (VPPR). CCVC estimates a cardiac period from complementary appearance and motion signals and uses recurrent motion landmarks to position fixed-length cycle views, preserving coherent contraction--relaxation evidence. Based on the resulting cycle representations, VPPR constructs real-case prototype pairs from training data with comparable end-diastolic volumes but different residual-volume ratios, derives local predictions through pairwise interpolation, and aggregates them using volume-conditioned soft routing based on feature similarity and ventricular-scale consistency. Experiments on EchoNet-Dynamic and EchoNet-Pediatric demonstrate that CyclePair-EF achieves state-of-the-art performance while providing interpretable predictions through ventricular-scale-compatible prototype pairs. Our code is available at \href{https://github.com/inhaowu/CyclePair-EF}{\texttt{https://github.com/inhaowu/CyclePair-EF}}.\par}
\end{tcolorbox}

\section{Introduction}
Left ventricular ejection fraction (LVEF)~\cite{kosaraju2017left}
estimation from echocardiography videos is commonly formulated as continuous video regression, but its target has a distinctive internal structure. Specifically, LVEF is defined by the relative reduction in ventricular volume from end diastole (ED) to end systole (ES), i.e., the relationship between the maximum and minimum ventricular states within a cardiac cycle. Estimating LVEF is therefore not merely a matter of mapping an arbitrary video clip to a scalar value. It requires recovering temporally coherent evidence of ventricular contraction and relaxation and characterizing the relative volume change independently of variations in absolute ventricular size. These two requirements make cardiac-cycle representation and scale-aware regression central to the task.

\begin{figure}[t]
    \centering
    \includegraphics[width=\textwidth]{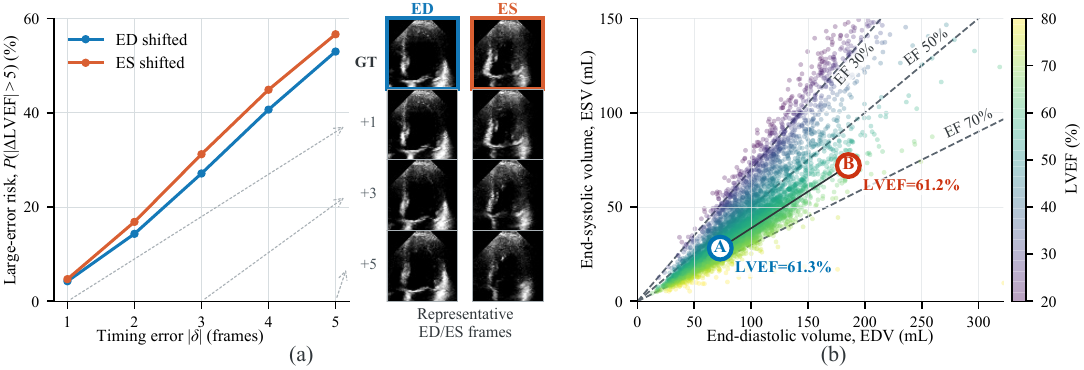}
\caption{
\textbf{Challenges of LVEF estimation.}
(a) Shifting the annotated end-diastolic (ED) or end-systolic (ES) frames on EchoNet-Dynamic by small temporal deviations progressively increases the risk of large LVEF estimation errors ($|\Delta\mathrm{LVEF}|>5$ percentage points).
(b) Similar LVEF values may correspond to different ventricular volume states, as illustrated by cases A and B with different EDV and ESV. These observations motivate cycle-aligned view construction and volume-conditioned prototype reasoning.
}
\label{fig:motivation}
\end{figure}

Existing video-based approaches typically sample fixed-length clips, encode their spatiotemporal representations, and directly regress scalar LVEF values~\cite{ouyang2020video,muhtaseb2022echocotr,maani2024coreecho}. However, both the temporal structure of the input and the ratio structure of the target remain largely implicit in this paradigm. 
Fixed-length clip sampling typically either ignores per-video cardiac periodicity or relies on an auxiliary ventricular segmentation model to anchor heartbeats~\cite{ouyang2020video}. Direct scalar regression also provides little structure for comparing a query with training cases that exhibit compatible ventricular scales. Although prototype-based methods improve interpretability through example-based prediction~\cite{hesse2022insightr,vaseli2023protoasnet,ghamary2025protoefnet}, existing prototype or prototype-pair formulations commonly organize reference cases according to the regression target or latent similarity, without explicitly controlling their ventricular volume states.

Our analysis in Fig.~\ref{fig:motivation} reveals the practical consequences of these limitations. As shown in Fig.~\ref{fig:motivation}(a), shifting the annotated ED or ES frames by small temporal deviations progressively increases the risk of large LVEF errors. Meanwhile, Fig.~\ref{fig:motivation}(b) shows that nearly identical LVEF values can arise from markedly different combinations of end-diastolic volume (EDV) and end-systolic volume (ESV). Therefore, LVEF similarity alone does not imply compatibility for case-based interpolation. In particular, a prototype pair with substantially different EDVs may define an interpolation direction that entangles ventricular-scale variation with the relative volume reduction of interest. These observations motivate a framework that explicitly aligns fixed-length inputs with cardiac periodicity and organizes continuous regression using scale-compatible ventricular volume states.

To address these issues, we propose \textbf{CyclePair-EF}, which estimates LVEF via the residual-volume ratio and integrates cycle-aligned representation construction with ventricular-volume-conditioned prototype regression. Specifically, Cardiac Cycle View Construction (CCVC) estimates a cardiac period from complementary appearance and motion signals and uses recurrent motion landmarks to position fixed-length views that preserve coherent contraction--relaxation evidence without ventricular segmentation or phase annotations. Based on the resulting cycle representations, Ventricular Volume-Conditioned Prototype Pair Regression (VPPR) organizes real training cases into ordered prototype pairs with comparable end-diastolic volumes but
different residual-volume ratios, derives local estimates through pairwise interpolation, and aggregates them using soft routing based on feature similarity and EDV consistency. Experiments on EchoNet-Dynamic and EchoNet-Pediatric demonstrate that CyclePair-EF achieves state-of-the-art performance, while comprehensive ablation and interpretability analyses validate the complementary contributions of cardiac-cycle-aware view construction and ventricular-volume-conditioned prototype pair regression.

Our main contributions are summarized as follows:
\begin{itemize}
    \item We present {CyclePair-EF}, a unified framework for interpretable LVEF estimation that integrates segmentation-free cardiac-cycle alignment with ventricular-scale-conditioned real-case prototype-pair reasoning over residual-volume ratios.

    \item We develop {CCVC}, a training-free cardiac cycle view construction module that estimates cardiac periodicity from complementary appearance and motion cues and anchors fixed-length sampling to recurrent motion landmarks without segmentation or phase supervision.

    \item We propose {VPPR}, which constructs real-case prototype pairs with comparable EDVs but distinct residual-volume ratios and combines within-pair interpolation, EMA real-anchor synchronization, and volume-conditioned soft routing for scale-compatible continuous regression.

    \item Experiments on EchoNet-Dynamic and EchoNet-Pediatric demonstrate state-of-the-art performance and validate the complementary benefits of cycle-aligned view construction and ventricular-volume-conditioned prototype regression.
\end{itemize}

\section{Related Work}

\paragraph{Left Ventricular Ejection Fraction Estimation.}
Existing methods estimate LVEF through ventricular segmentation, direct video regression, or spatio-temporal representation learning. EchoNet-Dynamic~\cite{ouyang2020video} combines segmentation with video-based estimation, while EchoCoTr~\cite{muhtaseb2022echocotr} and CoReEcho~\cite{maani2024coreecho} improve spatio-temporal regression. EchoGNN~\cite{mokhtari2022echognn}, EchoNarrator~\cite{thomas2024echonarrator}, and ProtoEFNet~\cite{ghamary2025protoefnet} enhance interpretability through graph, language, and prototype reasoning. Recent foundation models~\cite{vukadinovic2024echoprime,holste2024panecho,yang2025echocardmae,zhang2025echo,munim2026echojepa} learn transferable cardiac representations, while Q-PART~\cite{liu2025q} exploits quasi-periodic motion for pediatric LVEF regression. However, these methods generally predict scalar LVEF without jointly modeling cycle-coherent evidence and ventricular-scale-compatible real cases. CyclePair-EF addresses both aspects through cardiac-cycle view construction and volume-conditioned prototype reasoning.

\paragraph{Cardiac Phase and Cycle Modeling.}
Cardiac phase modeling focuses on localizing end-diastole (ED) and end-systole (ES) in echocardiographic videos. UVT~\cite{reynaud2021ultrasound} jointly performs ED/ES localization and LVEF estimation under explicit phase supervision, while DDSB~\cite{bu2024ddsb} detects cardiac phases through training-free deformation analysis. Yang et al.~\cite{yang2025latent} instead recover latent cardiac motion trajectories through self-supervised learning without ED/ES annotations. These methods primarily treat phase localization as the target task or as supervision for downstream estimation. In contrast, our method does not require exact ED/ES detection; it estimates a cardiac period and uses recurrent motion landmarks to construct fixed-length, cycle-aligned views for LVEF estimation.

\begin{figure}[t]
    \centering
    \includegraphics[width=0.98\textwidth]{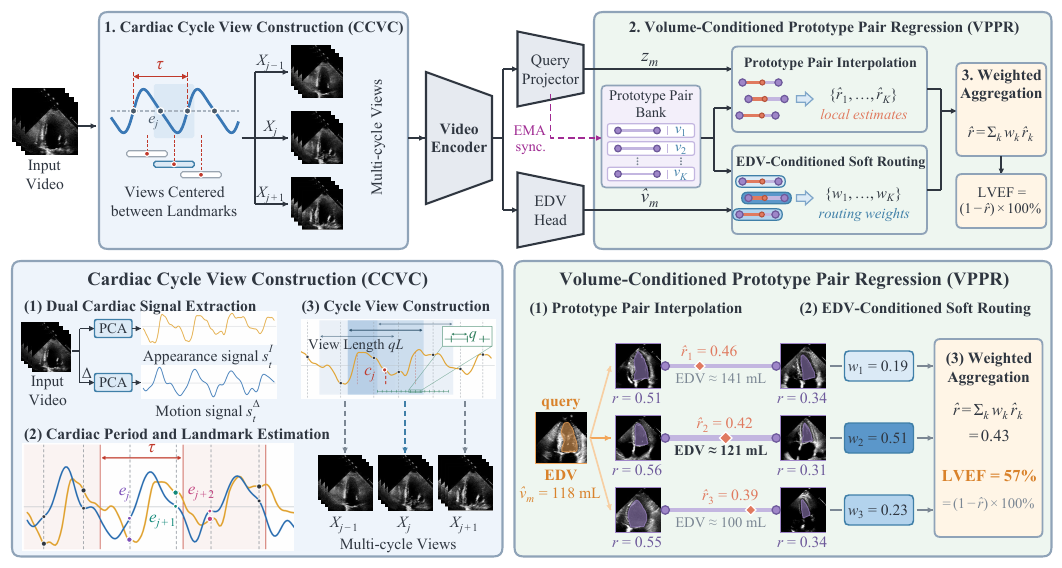}
    \caption{ 
\textbf{CyclePair-EF} estimates LVEF through residual-volume-ratio prediction
over cycle-aligned views and volume-compatible real-case prototype pairs.
CCVC constructs fixed-length cycle views from complementary appearance and
motion signals, while VPPR derives pairwise local estimates and aggregates them
using feature- and EDV-conditioned soft routing.
}
    \label{fig:framework}
\end{figure}

\paragraph{Prototype-based Regression.}
Prototype-based regression predicts continuous targets through comparisons with representative examples, offering intrinsic interpretability. INSightR-Net and ExPeRT~\cite{hesse2022insightr,hesse2024prototype} use prototype similarity, while ProtoASNet and ProtoEFNet~\cite{vaseli2023protoasnet,ghamary2025protoefnet} extend prototype reasoning to echocardiography. However, individual prototypes capture only local similarity and do not explicitly model continuous target progression. ProtoPairNet~\cite{gurung2026protopairnet} addresses this issue by inferring predictions from a sample's relative position within prototype pairs. For LVEF estimation, unconstrained pairs may entangle ventricular scale with relative contraction. CyclePair-EF instead constructs EDV-compatible prototype pairs from real training cases with EMA synchronization and applies volume-conditioned routing for physiologically meaningful regression.

\section{Methodology}

\subsection{Overview}
To model temporally coherent ventricular motion while accounting for inter-subject differences in ventricular scale, we predict LVEF via the equivalent residual-volume ratio\footnote{LVEF is defined as $\mathrm{LVEF}=(\mathrm{EDV}-\mathrm{ESV})/\mathrm{EDV}\times100\%=(1-r)\times100\%$, where EDV and ESV denote the end-diastolic and end-systolic ventricular volumes, respectively, and $r=\mathrm{ESV}/\mathrm{EDV}$ is the residual-volume ratio.}. As shown in Fig.~\ref{fig:framework}, \textbf{CyclePair-EF} comprises Cardiac Cycle View Construction (CCVC) and Ventricular Volume-Conditioned Prototype Pair Regression (VPPR). CCVC constructs fixed-length, cycle-aligned views from each echocardiographic video, while VPPR estimates the residual-volume ratio through pairwise interpolation and volume-conditioned routing over EDV-compatible real-case prototype pairs. The routed pairwise ratio estimates are aggregated and converted into the final LVEF estimate.

\subsection{Cardiac Cycle View Construction}
Reliable LVEF estimation requires coherent evidence of ventricular contraction
and relaxation. However, unanchored fixed-length sampling ignores variations
in cardiac-cycle duration and sampling phase, such that clips of identical
length may capture incomplete or misaligned cardiac motion. CCVC therefore
estimates the dominant cardiac period from complementary appearance and motion
signals and uses recurrent motion landmarks to position cycle-aligned views,
without ventricular segmentation, ED/ES annotations, or task-specific training.

\paragraph{Dual Cardiac Signal Extraction}
Accurate cardiac-cycle characterization requires complementary cues for cardiac states and motion transitions. Therefore, we extract appearance and motion signals from frames and inter-frame differences, respectively.
Given an input video $V=\{I_t\}_{t=0}^{T-1}$, where
$I_t\in\mathbb{R}^{H\times W}$ and $H$ and $W$ denote the frame height and width, CCVC first applies temporal median filtering to obtain $\{\bar I_t\}_{t=0}^{T-1}$. 
Each filtered frame is vectorized as
$\mathbf{x}_t=\operatorname{vec}(\bar I_t)\in\mathbb{R}^{P}$, where
$P=HW$ and $\operatorname{vec}(\cdot)$ flattens the frame into a pixel vector.
The inter-frame difference is defined as
$\mathbf{d}_t=\mathbf{x}_t-\mathbf{x}_{t-1}$ for $t=1,\ldots,T-1$.
PCA is independently applied to the frame and difference sequences after
subtracting their respective temporal means.
\begin{equation}
s_t^{I}
=
(\mathbf{x}_t-\bar{\mathbf{x}})^{\top}\mathbf{v}_{I},
\qquad
s_t^{\Delta}
=
(\mathbf{d}_t-\bar{\mathbf{d}})^{\top}\mathbf{v}_{\Delta},
\label{eq:dual_signal}
\end{equation}
where $\bar{\mathbf{x}}$ and $\bar{\mathbf{d}}$ are the temporal means, and $\mathbf{v}_{I}$ and $\mathbf{v}_{\Delta}$ are their
leading principal directions. 
The resulting signals $s^{I}$ and $s^{\Delta}$ capture dominant
frame-level variation and inter-frame motion, respectively.

\paragraph{Cardiac Period and Landmark Estimation}
To characterize cardiac periodicity, CCVC combines the appearance and motion
signals into a fused periodic signal:
\begin{equation}
s^{\mathrm{per}}
=
\frac{1}{2}
\left[
z(s^{I})+z(s^{\Delta})
\right],
\end{equation}
where $z(\cdot)$ denotes z-score standardization over time. CCVC estimates the
dominant cardiac frequency $f^\star$ from the Fourier spectrum within a physiologically plausible
heart-rate range and computes the corresponding period in frames as
$\tau=\operatorname{round}(F/f^\star)$, where $F$ is the video frame rate.
The estimated period provides coarse temporal organization, while recurrent
motion landmarks provide local anchors for cycle-view construction. Within
each approximate cycle, 
CCVC identifies zero crossings of the motion
signal, i.e., indices $t$ satisfying
$s_t^\Delta s_{t+1}^\Delta\leq0$, and retains those located near prominent
extrema of $s^{I}$.
The retained candidates form an ordered landmark sequence
$\mathcal{E}=\{e_j\}_{j=1}^{J}$, where $e_1<\cdots<e_J$. These landmarks represent recurrent motion transitions and serve as temporal
anchors for positioning the cycle views.
Further details of period estimation and landmark filtering are provided in Algorithm~\ref{alg:ccvc}.

\paragraph{Cycle View Construction}
The detected landmarks provide local temporal anchors, but sampling around a single landmark may capture only one side of the cardiac transition and remain sensitive to landmark localization errors. CCVC therefore centers each fixed-length view between two adjacent landmarks, providing balanced temporal context for the intervening contraction--relaxation process. 
Specifically, for the
$j$-th adjacent landmark pair $(e_j,e_{j+1})$, $j=1,\ldots,J-1$, the
sampling center is defined as
$c_j=\lfloor(e_j+e_{j+1})/2\rfloor$.
Given a view length $L$ and temporal stride $q$, CCVC constructs the $j$-th
cycle view as
$X_j=\{I_{a_j+q\ell}\}_{\ell=0}^{L-1}$, where
$a_j=\operatorname{clip}_{[0,T-1-q(L-1)]}
\left(c_j-\left\lfloor q(L-1)/2\right\rfloor\right)$
is the clipped starting index, ensuring that all sampled frames remain within
the video boundaries. The $M$ valid views form the cardiac cycle view set $\mathcal{C}(V)=\{X_m\}_{m=1}^{M}$.

\subsection{Volume-Conditioned Prototype Pair Regression} 

Although CCVC provides temporally coherent cycle views, LVEF regression remains challenging because similar residual-volume ratios may correspond to different ventricular scales. Prototype pairs selected only by target values or feature similarity may therefore define physiologically incompatible
interpolation directions, entangling ventricular-size variation with relative
contraction. VPPR addresses this issue by assigning distinct roles to the two
volume variables: the residual-volume ratio defines the interpolation coordinate,
while EDV conditions prototype-pair construction and query-specific routing.  Each query is then estimated
from multiple EDV-compatible real-case pairs, whose local predictions are
aggregated according to both feature similarity and ventricular-scale
consistency.

\paragraph{Cycle View Representation} Given the cycle-view set $\mathcal{C}(V)$, VPPR encodes each cycle view into a compact query representation while estimating its ventricular scale. For the $m$-th cycle view $X_m$, we use the MViT-v2-S video encoder $f_{\psi}$ from EchoPrime~\cite{vukadinovic2024echoprime} to extract a global \texttt{[CLS]} representation $h_m=f_{\psi}(X_m)\in\mathbb{R}^{768}$. A trainable projector $g_{\theta}$ maps $h_m$ to the $\ell_2$-normalized query embedding $z_m=\operatorname{norm}(g_{\theta}(h_m))\in\mathbb{R}^{256}$. In parallel, an auxiliary EDV head $q_{\phi}$ predicts the ventricular scale $\widehat{v}_m=q_{\phi}(h_m)$ for volume-conditioned routing.

\paragraph{Prototype Pair Bank Construction}

ProtoPairNet~\cite{gurung2026protopairnet} performs continuous regression by
interpolating between the endpoints of individual prototype pairs. VPPR
retains this local interpolation principle but introduces a structured
prototype pair bank for LVEF estimation. Specifically, real-case prototype
pairs are constructed exclusively from training cases and organized on a
two-dimensional grid defined by EDV and residual-volume ratio, ensuring that
no test case can retrieve itself. Within each EDV bin, the two endpoints of a
pair are selected near distinct residual-ratio targets while being constrained
to have comparable EDV. Each pair therefore defines a local residual-ratio
regression axis between ventricular-scale-compatible cases. Specifically, a
prototype pair is defined as
$\mathcal{P}=\left(p^{L},p^{R}\right)$, $p^{L},p^{R}\in\mathbb{R}^{256}$.
The endpoint representations are obtained using the same encoder and
projector as the query representations. Each endpoint $p^{q}$ is associated
with a residual-volume ratio $r^{q}$ and a log-EDV value $v^{q}$,
$q\in\{L,R\}$. To construct the two-dimensional bank, each training case $i$
is characterized by its log-EDV $v_i$ and residual-volume ratio
$r_i=1-\mathrm{LVEF}_i/100$. The cases are first divided into $S$
log-EDV quantile bins. Within each bin, $R$ residual-ratio targets are
uniformly distributed across the available range. For every target, two real
cases are selected near residual-ratio values separated by $\Delta_r$, while
satisfying
\begin{equation}
r^{L}<r^{R},
\qquad
|v^{L}-v^{R}|\leq\delta_v.
\end{equation}
Repeating this procedure across all EDV bins and ratio targets yields an
$S\times R$ bank of $K=SR$ prototype pairs, providing balanced residual-ratio
coverage and scale-compatible local axes for EDV-conditioned routing (see Algorithm~\ref{alg:vppr_bank} and Fig.~\ref{fig:prototype_pair_bank_geometry}).

\paragraph{Prototype Pair Interpolation}

Given $K$ prototype pairs
$\{(p_k^L,p_k^R)\}_{k=1}^{K}$, each pair provides a local residual-volume-ratio estimate. Let $a_k=p_k^R-p_k^L$ denote the axis of the
$k$-th pair. The query representation $z_m$ is projected onto this axis:
\begin{equation}
\alpha_{mk}
=
\frac{(z_m-p_k^L)^\top a_k}{\|a_k\|_2^2}.
\end{equation}
The corresponding local residual-volume-ratio estimate is obtained by
interpolating the endpoint ratios:
\begin{equation}
\widehat r_{mk}
=
r_k^L
+
\operatorname{clip}(\alpha_{mk}, 0, 1)
(r_k^R-r_k^L).
\end{equation}
Thus, each prototype pair acts as a bounded local regressor whose prediction
lies between the residual-volume ratios of its two real-case endpoints.

\paragraph{EDV-Conditioned Soft Routing.}
Although each prototype pair provides a local estimate, its relevance
depends on both how well its axis explains the query representation and
whether its ventricular scale is compatible with the query. VPPR therefore
performs soft routing jointly based on feature and EDV compatibility.
Feature compatibility is measured by the squared perpendicular distance from
$z_m$ to the axis of the $k$-th prototype pair
$d_{mk}=\left\|z_m-p_k^L-\alpha_{mk}a_k\right\|_2^2$.
Let $v_k=\frac{v_k^L+v_k^R}{2}$ denote the representative scale of pair $k$. Using the EDV estimate $\widehat v_m$ predicted by the auxiliary EDV head, the routing logit is defined as
\begin{equation}
\ell_{mk}
=
-\frac{d_{mk}}{\tau_f}
-\lambda_v
\frac{(\widehat v_m-v_k)^2}{\tau_v},
\end{equation}
where $\tau_f$ and $\tau_v$ control the sensitivities to feature and EDV
discrepancies, respectively, and $\lambda_v$ balances their contributions.
The routing weights are obtained through global normalization over all $K$
prototype pairs:
\begin{equation}
w_{mk}
=
\frac{\exp(\ell_{mk})}
{\sum_{k'=1}^{K}\exp(\ell_{mk'})}.
\end{equation}

The feature term favors pair axes close to the query representation, while
the EDV term directs the query toward ventricular-scale-compatible regions
of the structured bank. The local estimates are aggregated to obtain the prediction for cycle view
$m$:
\begin{equation}
\widehat r_m
=
\sum_{k=1}^{K}
w_{mk}\widehat r_{mk}.
\end{equation}
 
Finally, predictions from all $M$ cycle views are averaged and converted to
LVEF:
\begin{equation}
\widehat r
=
\frac{1}{M}
\sum_{m=1}^{M}\widehat r_m,
\qquad
\widehat y
=
100(1-\widehat r).
\end{equation}

\paragraph{Real-Anchor Synchronization}
Unlike methods that optimize free latent prototypes and subsequently project
them onto training samples~\cite{chen2019looks,gurung2026protopairnet}, VPPR
uses real training cases as prototype endpoints throughout training. Their
representations are computed using the same encoder and projector as the
query representations. As these networks are updated, VPPR synchronizes the
stored endpoint representations with the evolving feature space through an
exponential moving average (EMA). The process is as follows:
\begin{equation}
p_k^{q,(e)}
=
\operatorname{norm}\!\left(
\beta p_k^{q,(e-1)}
+
(1-\beta)\widetilde p_k^{q,(e)}
\right), q\in\{L,R\},
\end{equation}
where $\beta$ denotes the EMA momentum. This synchronization continuously aligns the prototype bank with the evolving representation space while preserving the correspondence between every prototype and its originating training video.

\subsection{Learning Objective}

The three objectives of CyclePair-EF are jointly optimized through residual-volume-ratio regression, ventricular-scale estimation, and prototype-space regularization. The residual-volume ratio is supervised by the mean squared error,
\begin{equation}
\mathcal{L}_{\mathrm{ratio}} = \frac{1}{N}
\sum_{n=1}^{N}(\widehat r_n-r_n)^2,
\end{equation}
where $N$ is the number of sampled cycle views. The ventricular-scale head is optimized using the Smooth L1 loss,
\begin{equation}
\mathcal{L}_{\mathrm{scale}} = \frac{1}{N}
\sum_{n=1}^{N}
\operatorname{SmoothL1}
(\widehat v_n,v_n).
\end{equation}

To regularize the representation space, we encourage each cycle representation to remain close to anchors with similar residual-volume ratios. Inspired by Rank-N-Contrast~\cite{zha2023rank}, the prototype regularization is

\begin{equation}
\mathcal{L}_{\mathrm{prototype}}
=
\frac{1}{N}
\sum_{n=1}^{N}
\sum_{a=1}^{2K}
\pi_{na}
(1-z_n^\top p_a),
\end{equation}
where $\pi_{na}=\operatorname{softmax}_{a} \left(-\frac{|r_n-r_a|}{\tau_y}\right)$, $r_a$ is the residual-volume ratio of anchor $p_a$, and $\tau_y$ controls the concentration of the ratio-aware weights.

The overall objective is
\begin{equation}
\mathcal{L} = \lambda_1\mathcal{L}_{\mathrm{ratio}} + \lambda_2\mathcal{L}_{\mathrm{scale}} + \lambda_3\mathcal{L}_{\mathrm{prototype}},
\end{equation}
where $\lambda_1$, $\lambda_2$, and $\lambda_3$ balance the three objectives.

\section{Experiments}

\begin{table}[t]
    \centering
    \small
    \begin{tabularx}{\textwidth}{@{}
        >{\raggedright\arraybackslash}X
        *{8}{c}
        @{}}
        \toprule
        \multirow{2}{*}{Method}
        & \multicolumn{4}{c}{EchoNet-Dynamic}
        & \multicolumn{4}{c}{EchoNet-Pediatric} \\
        \cmidrule(lr){2-5}
        \cmidrule(lr){6-9}
        & MAE $\downarrow$
        & RMSE $\downarrow$
        & MAPE (\%) $\downarrow$
        & $R^2 \uparrow$
        & MAE $\downarrow$
        & RMSE $\downarrow$
        & MAPE (\%) $\downarrow$
        & $R^2 \uparrow$ \\
        \midrule

        EchoNet-Dynamic~\cite{ouyang2020video}
            & 4.10 & 5.30 & 8.51 & 0.81
            & 4.11 & 5.69 & 8.70 & 0.76 \\

        EchoCoTr-S~\cite{muhtaseb2022echocotr}
            & 3.95 & 5.17 & 11.65 & 0.82
            & 4.11 & 5.93 & 8.76 & 0.74 \\
            
        EchoGraphs~\cite{thomas2022light}
            & 4.01 & 5.36 & 8.51 & 0.81
            & 4.36 & 6.12 & 9.29 & 0.69 \\

        CoReEcho~\cite{maani2024coreecho}
            & 3.90 & 5.13 & 8.27 & 0.82
            & 4.73 & 6.50 & 10.67 & 0.69 \\
            
        EchoPrime-FT~\cite{vukadinovic2024echoprime}
            & \underline{3.76} & 4.95 & 7.86 & \underline{0.84}
            & 4.12 & 5.62 &   \underline{8.56} & 0.76 \\

        PanEcho-FT~\cite{holste2024panecho}
            & 4.56 & 6.20 & 10.07 & 0.74
            & 4.37 & 6.14 & 9.81 & 0.72 \\

        Echo-E$^3$Net~\cite{heidari2025echo}
            & 3.93 & 5.20 & 8.27 & 0.82
            & 4.57 & 6.50 & 9.99 & 0.66 \\

        EchoCardMAE~\cite{yang2025echocardmae}
            & 3.78 & 4.94 &  \underline{7.78} & \underline{0.84}
            & \underline{4.01} & \underline{5.56} & 8.81 & \underline{0.77} \\

        Echo-Vision-FM~\cite{zhang2025echo}
            & 4.83 & 6.38 & 10.13 & 0.73
            & 6.35 & 8.84 & 14.43 & 0.42 \\

        ProtoEFNet~\cite{ghamary2025protoefnet}
            & 4.07 & 5.47 & 12.44 & 0.80
            & 4.35 & 6.37 & 9.83 & 0.67 \\

        EchoJEPA-L-FT~\cite{munim2026echojepa}
            & 4.35 & 5.81 & 8.98 & 0.77
            & 4.34 & 6.16 & 9.71 & 0.72 \\

        MCSDR~\cite{lv2026generative}
            & \underline{3.76} & \underline{4.82} & \textbf{7.62} & \underline{0.84}
            & {4.26} & {5.88} & {8.86} & {0.74} \\

        \midrule
        \rowcolor{rowhl} \textbf{CyclePair-EF (Ours)}
            & \textbf{3.65}
            & \textbf{4.79}
            & \textbf{7.62}
            & \textbf{0.85}
            & \textbf{3.86}
            & \textbf{5.34}
            & \textbf{8.11}
            & \textbf{0.79} \\
        \bottomrule
    \end{tabularx}
    \caption{
    Comparison with state-of-the-art LVEF estimation methods on EchoNet-Dynamic and
    EchoNet-Pediatric. \textbf{Best} and \underline{Second-best} are highlighted.
    }
    \label{tab:lvef_comparison}
\end{table}

\subsection{Experiment Setup}
\paragraph{Datasets and Evaluation Metrics.}

We evaluate CyclePair-EF on the public EchoNet-Dynamic~\cite{ouyang2020video} and EchoNet-Pediatric~\cite{reddy2023video} datasets. EchoNet-Dynamic contains 10,030 apical four-chamber (A4C) echocardiography videos with official training/validation/test splits of 7,465/1,288/1,277. 
For EchoNet-Pediatric, we use the A4C subset containing 3,284 videos and follow the official 10-fold partition, using folds 0--7 for training, fold~8 for validation, and fold~9 for testing, with 2,580/336/368 videos, respectively. 
Following the evaluation protocol in EchoPrime~\cite{vukadinovic2024echoprime}, we report mean absolute error (MAE), root mean squared error (RMSE), mean absolute percentage error (MAPE), and the coefficient of determination ($R^2$).

\paragraph{Implementation Details.}

We initialize the video encoder with the pretrained EchoPrime MViT-v2-S
checkpoint~\cite{vukadinovic2024echoprime} and fine-tune the model end-to-end
for up to 25 epochs. The prototype bank contains $K{=}64$ real-case pairs
arranged in an $8{\times}8$ grid over EDV scale and residual-volume ratio.
We set the target residual-ratio gap to $\Delta_r{=}0.12$, constrain the
endpoint log-EDV difference to at most $0.10$, and update the anchor
representations after each epoch using EMA with momentum $\beta{=}0.9$.
For each pair of adjacent CCVC motion landmarks, we center a fixed-length temporal window ($L{=}16$ frames, stride $q{=}4$, spanning $q(L{-}1){=}60$ frames within a 64-frame sampling footprint)
at their midpoint to obtain a 16-frame cycle view. The original $112{\times}112$ frames are center-cropped by 10\% and
resized to $224{\times}224$ using bicubic interpolation. During training, two
cycle views are independently sampled from each video. At validation and test
time, predictions from all detected cycle views are averaged in the
residual-ratio space before conversion to LVEF.
We optimize the model using AdamW with backbone and head learning rates of
$1{\times}10^{-5}$ and $3{\times}10^{-5}$, respectively, a weight decay of
$1{\times}10^{-4}$, and a batch size of 20. All experiments are conducted on NVIDIA H100 GPUs.

\begin{table}[t]
    \centering
    \small
    \begin{tabularx}{\textwidth}{@{}
        >{\raggedright\arraybackslash}X
        *{8}{c}
        @{}}
        \toprule
        \multirow{2}{*}{Variant}
        & \multicolumn{4}{c}{EchoNet-Dynamic}
        & \multicolumn{4}{c}{EchoNet-Pediatric} \\
        \cmidrule(lr){2-5}
        \cmidrule(lr){6-9}
        & MAE $\downarrow$
        & RMSE $\downarrow$
        & MAPE (\%) $\downarrow$
        & $R^2 \uparrow$
        & MAE $\downarrow$
        & RMSE $\downarrow$
        & MAPE (\%) $\downarrow$
        & $R^2 \uparrow$ \\
        \midrule
        Direct MLP
            & 3.93 & 5.20 & 8.24 & 0.82
            & 4.01 & \underline{5.47} & \underline{8.20} & \underline{0.78} \\
        w/o CCVC
            & 3.75 & \underline{4.89} & 7.96 & \underline{0.84}
            & 3.95 & 5.51 & 8.35 & 0.77 \\
        w/o VPPR
            & 3.75 & 4.92 & 7.90 & \underline{0.84}
            & 3.93 & 5.50 & 8.52 & 0.77 \\
        w/o VPPR + EDV head
            & \underline{3.74} & \underline{4.89} & 7.93 & \underline{0.84}
            & \underline{3.92} & 5.52 & 8.43 & 0.77 \\
        w/o $\mathcal{L}_{\mathrm{prototype}}$
            & 3.75 & 4.95 & \underline{7.82} & \underline{0.84}
            & 4.00 & 5.55 & 8.41 & 0.77 \\
        \midrule
        \rowcolor{rowhl} \textbf{CyclePair-EF (Ours)}
            & \textbf{3.65} & \textbf{4.79} & \textbf{7.62} & \textbf{0.85}
            & \textbf{3.86} & \textbf{5.34} & \textbf{8.11} & \textbf{0.79} \\
        \bottomrule
    \end{tabularx}
    \caption{
    Ablation of CyclePair-EF on EchoNet-Dynamic and EchoNet-Pediatric. All variants share the same EchoPrime backbone: ``Direct MLP'' uses random clip sampling with an MLP head, ``w/o CCVC'' replaces CCVC with random clip sampling, and ``w/o VPPR'' replaces VPPR with an MLP head. \textbf{Best} and \underline{Second-best} are highlighted.
    }
    \label{tab:framework_ablation}
\end{table}

\begin{table}[t]
    \centering
    \small
    \begin{tabularx}{\textwidth}{@{}
        >{\raggedright\arraybackslash}X
        *{8}{c}
        @{}}
        \toprule
        \multirow{2}{*}{Method}
        & \multicolumn{4}{c}{EchoNet-Dynamic}
        & \multicolumn{4}{c}{EchoNet-Pediatric} \\
        \cmidrule(lr){2-5}
        \cmidrule(lr){6-9}
        & MAE $\downarrow$
        & RMSE $\downarrow$
        & MAPE (\%) $\downarrow$
        & $R^2 \uparrow$
        & MAE $\downarrow$
        & RMSE $\downarrow$
        & MAPE (\%) $\downarrow$
        & $R^2 \uparrow$ \\
        \midrule
        Random sampling
            & 3.93 & 5.20 & 8.24 & 0.82
            & \underline{4.01} & \textbf{5.47} & \textbf{8.20} & \textbf{0.78} \\
        Uniform sampling
            & 4.30 & 5.74 & 9.25 & 0.78
            & 4.26 & 5.78 & 9.24 & 0.75 \\
        Sliding window
            & 3.83 & \underline{4.97} & 8.13 & \underline{0.83}
            & 4.05 & 5.63 & \underline{8.42} & 0.76 \\
        LV segmentation
            & \underline{3.80} & \underline{4.97} & \underline{8.11} & \textbf{0.84}
            & 4.12 & 5.63 & 8.57 & 0.76 \\
        \midrule
        \rowcolor{rowhl} \textbf{CCVC (Ours)}
            & \textbf{3.75} & \textbf{4.92} & \textbf{7.90} & \textbf{0.84}
            & \textbf{3.93} & \underline{5.50} & 8.52 & \underline{0.77} \\
        \bottomrule
    \end{tabularx}
    \caption{
    Comparison of sampling strategies on EchoNet-Dynamic and EchoNet-Pediatric using the same EchoPrime encoder with an MLP head. \textbf{Best} and \underline{Second-best} are highlighted.
    }
    \label{tab:sampling_strategy_dynamic}
\end{table}

\subsection{Comparison with State-of-the-Art Methods}
We compare CyclePair-EF with representative LVEF estimation methods, including CoReEcho~\cite{maani2024coreecho}, ProtoEFNet~\cite{ghamary2025protoefnet}, and MCSDR~\cite{lv2026generative}, as well as recent echocardiography foundation models. In Table~\ref{tab:lvef_comparison}, CyclePair-EF achieves the best performance across all four evaluation metrics on both EchoNet-Dynamic and EchoNet-Pediatric, demonstrating consistent accuracy across adult and pediatric echocardiography datasets. 
Compared with the strongest baseline on each dataset, CyclePair-EF reduces the MAE from 3.76 (MCSDR) to 3.65 on EchoNet-Dynamic and from 4.01 (EchoCardMAE) to 3.86 on EchoNet-Pediatric, while also achieving lower RMSE, equal or lower MAPE, and higher $R^2$.
Furthermore, CyclePair-EF outperforms ProtoEFNet, the most closely related interpretable method, indicating that cardiac-cycle-aware view construction together with ventricular-volume-conditioned prototype pair regression provides more accurate and physiologically meaningful LVEF estimation without sacrificing intrinsic interpretability.

\begin{table}[t]
    \centering
    \small
    \setlength{\tabcolsep}{6pt}

    \begin{tabularx}{0.80\textwidth}{@{}>{\raggedright\arraybackslash}Xcccc@{}}
\toprule
\multirow{2}{*}[-1.5ex]{Method}
& \multirow{2}{*}[-1.5ex]{%
    \shortstack[c]{LVEF\\MAE$\downarrow$}}
& \multicolumn{3}{c}{Top-5 Evidence Alignment} \\
\cmidrule(lr){3-5}
&
& \shortstack[c]{EF-Align$\downarrow$}
& \shortstack[c]{EDV-Align$\downarrow$}
& \shortstack[c]{EDV-Corr$\uparrow$} \\
\midrule

        Individual proto.
        & 3.77 & 5.23 & 27.29 & 0.48 \\

        Scalar proto.\ pairs
        & 3.70 & \textbf{4.20} & 26.02 & 0.54 \\

        w/o EDV routing
        & 3.68 & 4.50 & 30.49 & 0.28 \\

        w/o Real-anc.\ syn.
        & 3.68 & 4.54 & 20.63 & 0.76 \\

        \rowcolor{rowhl} \textbf{VPPR (Ours)}
        & \textbf{3.65} & 4.27 & \textbf{19.74} & \textbf{0.80} \\
        \bottomrule
    \end{tabularx}
    \caption{
    Ablation of VPPR on EchoNet-Dynamic ($n=1{,}277$). EF-Align@5 and EDV-Align@5 (mL) measure routing-weighted top-5 mean absolute gaps; EDV-Corr@5 measures log-EDV Pearson correlation.
    }
    \label{tab:VPPR_ablation}
\end{table}

\begin{table}[t]
    \centering
    \small
    \setlength{\tabcolsep}{6pt}

    \begin{tabularx}{0.80\textwidth}{@{}
        >{\raggedright\arraybackslash}X
        c c c
        @{}}
        \toprule
        LVEF Range
        & $n$
        & w/o VPPR
        & \textbf{CyclePair-EF} \\
        \midrule

        Reduced ($<40\%$)
            & 160
            & 5.55
            & \textbf{5.17}$_{\textcolor{red}{\downarrow 0.38}}$ \\

        Mildly reduced ($40\%\le\mathrm{LVEF}<50\%$)
            & 125
            & 5.24
            & \textbf{4.96}$_{\textcolor{red}{\downarrow 0.28}}$ \\

        Abnormal ($<50\%$)
            & 285
            & 5.41
            & \textbf{5.08}$_{\textcolor{red}{\downarrow 0.33}}$ \\

        Preserved ($\ge 50\%$)
            & 992
            & 3.28
            & \textbf{3.24}$_{\textcolor{red}{\downarrow 0.04}}$ \\

        \midrule
        Overall
            & 1277
            & 3.75
            & \textbf{3.65}$_{\textcolor{red}{\downarrow 0.10}}$ \\
        \bottomrule
    \end{tabularx}

    \caption{
    LVEF MAE across target ranges on EchoNet-Dynamic (w/o VPPR denotes CCVC with a direct MLP head; $\Delta$ shows differences of reported MAEs).
    }
    \label{tab:stratified}
\end{table}

\subsection{Ablation and Analysis}

\paragraph{Component Analysis.}
We first evaluate the contribution of each component in CyclePair-EF. As shown in Table~\ref{tab:framework_ablation}, the direct MLP baseline obtains an MAE of $3.93$, whereas the complete model reduces it to $3.65$ and improves $R^2$ from $0.82$ to $0.85$. Removing CCVC or VPPR increases MAE to $3.75$, showing that cycle-aligned temporal evidence and volume-conditioned prototype regression provide complementary
benefits. Excluding $\mathcal{L}_{\mathrm{prototype}}$ similarly raises MAE to $3.75$, indicating that ratio-aware representation regularization further supports prototype-based regression. Adding the auxiliary EDV head to the w/o VPPR variant yields an MAE of $3.74$, confirming that the improvement of VPPR arises from scale-conditioned prototype reasoning rather than auxiliary EDV supervision alone. The same trend holds on EchoNet-Pediatric, where CyclePair-EF reduces MAE from $4.01$ (Direct MLP) to $3.86$ and improves $R^2$ from $0.78$ to $0.79$, outperforming every ablated variant across all four metrics.

\paragraph{Effect of Cardiac Cycle View Construction.}
Table~\ref{tab:sampling_strategy_dynamic} compares CCVC with random,
uniform, sliding-window, and LV-segmentation-guided sampling under the same
EchoPrime encoder and MLP regression head (w/o VPPR) on both datasets. On EchoNet-Dynamic, CCVC achieves the best performance across all four metrics, reducing MAE from $3.83$ (sliding window) and $3.80$ (LV segmentation) to $3.75$, while lowering RMSE to $4.92$ and MAPE to $7.90\%$. On EchoNet-Pediatric, CCVC likewise achieves the lowest MAE ($3.93$), improving over sliding-window ($4.05$) and LV-segmentation-guided ($4.12$) sampling. These results
indicate that aligning fixed-length views with recurrent cardiac motion
provides more informative contraction--relaxation evidence than both
conventional temporal sampling and segmentation-based keyframe sampling,
without requiring ventricular segmentation or phase annotations. Additional analyses of CCVC, including ED/ES landmark localization on EchoNet-Dynamic and EchoNet-Pediatric, are provided in Table~\ref{tab:phase_localization_appendix} (Appendix~C).

\begin{figure}[!t]
    \centering
   \includegraphics[width=0.78\textwidth]{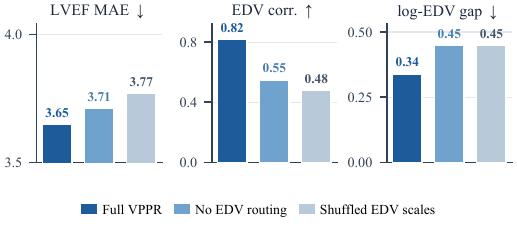}
    \caption{Effect of inference-time EDV-conditioned soft routing interventions (without retraining) on EchoNet-Dynamic ($n=1{,}277$). LVEF MAE is in percentage points; EDV corr.\ and log-EDV gap are computed over all-$K$ routing-weighted pairs.}
    \label{fig:conditional_routing}
\end{figure}

\paragraph{Effect of Volume-Conditioned Prototype Pair Regression.}

Tables~\ref{tab:framework_ablation} and~\ref{tab:VPPR_ablation} compare VPPR
with direct regression and alternative prototype formulations. The MAE
decreases from $3.77$ with individual prototypes to $3.70$ with scalar
prototype pairs and further to $3.65$ with VPPR, indicating that pairwise
interpolation provides a more informative local regression axis and that EDV
conditioning prevents scale-incompatible comparisons. Removing either
EDV-conditioned routing or real-anchor synchronization increases the MAE to
$3.68$, confirming the importance of both pair selection and prototype
consistency. To assess retrieved-case compatibility, EF-Align@5 and EDV-Align@5
measure the mean absolute LVEF and EDV gaps between each query and its
routing-weighted top-5 evidence, while EDV-Corr@5 measures their Pearson
correlation in log-EDV. Compared with the variant without EDV-conditioned
routing, VPPR reduces EDV-Align@5 from $30.49$ to $19.74$\,mL and increases
EDV-Corr@5 from $0.28$ to $0.80$, while maintaining comparable EF-Align@5. This
improved scale alignment, together with the larger gains in reduced and mildly
reduced LVEF cases shown in Table~\ref{tab:stratified}, suggests that
scale-compatible pairwise reasoning is particularly effective for estimating
impaired ventricular function.

\begin{figure}[t]
    \centering
    \includegraphics[width=0.60\textwidth]{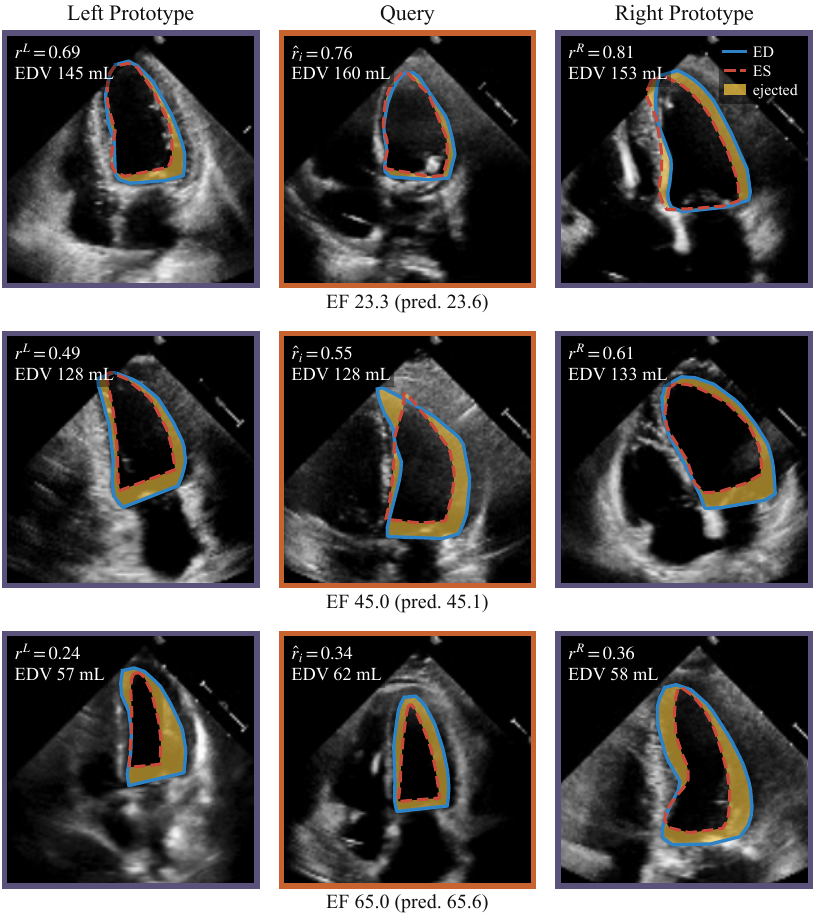}
    \caption{
    \textbf{Real-case prototype-pair evidence retrieved by VPPR.}
    Each row presents a test query (orange) and its top-ranked prototype pair (purple), comprising real training cases with comparable EDVs and ordered residual-volume ratios ($r^{L}<r^{R}$). Solid blue and dashed red contours mark ground-truth ED and ES annotations, while the shaded region indicates the reduction in LV cavity area during contraction.
    }
    \label{fig:prototype_cases}
\end{figure}

\paragraph{Analysis of EDV-Conditioned Soft Routing.}
To verify whether the improvement of VPPR arises from EDV-aware pair selection,
we conduct controlled inference-time interventions on the trained CyclePair-EF
checkpoint without retraining (complementing the independently trained ablation
in Table~\ref{tab:VPPR_ablation}). As shown in
Fig.~\ref{fig:conditional_routing}, removing EDV information at inference time
increases the LVEF MAE from $3.65$ to $3.71$, decreases the
query--pair EDV correlation from $0.82$ to $0.55$, and increases the weighted
log-EDV gap from $0.34$ to $0.45$. This indicates that feature similarity alone
may retrieve visually relevant but ventricular-scale-incompatible pairs.
Shuffling the pair-level EDV scales further increases the MAE to $3.77$ and
reduces the EDV correlation to $0.48$, despite a similar log-EDV gap of $0.45$,
showing that incorrect scale information disrupts case-wise query--pair
correspondence. These results confirm that accurate EDV conditioning improves
regression by prioritizing ventricular-scale-compatible reference pairs.

\subsection{Qualitative Visualization} 
Furthermore, Fig.~\ref{fig:prototype_cases} illustrates how VPPR grounds its
predictions in clinically interpretable evidence from real patients. Each
query is linked to two real training cases with comparable EDV but distinct
residual-volume ratios, allowing its predicted ratio to be interpolated
between two concrete reference states. The shaded region between the ED and
ES contours visualizes the reduction in LV cavity area during contraction.
The decrease in the shaded area from the left to the right prototype reflects
the increasing residual-volume ratio, making the interpolation anatomically
interpretable. 

Additional evaluations on foundation model adaptation across four pretrained
encoders and zero-shot longitudinal $\Delta\mathrm{EF}$ estimation on
MIMIC-IV-Echo are provided in Tables~\ref{tab:fm_adaptation}
and~\ref{tab:longitudinal_deltaef}.

\section{Conclusion}
We introduce CyclePair-EF, a framework that estimates LVEF by reasoning about relative ventricular volume change from cycle-aligned echocardiographic evidence. CCVC constructs fixed-length views anchored to recurrent cardiac motion without phase or segmentation supervision, while VPPR predicts the residual-volume ratio through EDV-conditioned reasoning over real-case prototype pairs. Experiments on EchoNet-Dynamic and EchoNet-Pediatric demonstrate strong performance (3.65 and 3.86 MAE, respectively) across adult and pediatric cohorts, while retaining traceable case-based predictions. Future work will extend this framework to multi-view echocardiographic analysis and prospective multi-center clinical validation.

\FloatBarrier
\bibliographystyle{unsrtnat}
\bibliography{references}
 
\clearpage
\appendix
\section*{Appendix}
\addcontentsline{toc}{section}{Appendix}

\section{Additional Details of CCVC}

This section specifies the implementation details and summarizes the complete CCVC procedure.

\subsection{Additional Implementation Details}

\paragraph{Signal Processing and Period Fallback.}
Frames are converted to grayscale and temporally median-filtered before PCA.
The appearance and motion signals are computed using the principal singular
vectors of the centered frame and difference matrices, respectively. The
motion signal is optionally band-pass filtered within the admissible cardiac frequency
range, while the appearance signal is temporally smoothed before landmark
detection. We set $s_0^\Delta=s_1^\Delta$ to match the lengths of the two
signals. In our implementation, the spectral search is restricted to
$40$--$180$ beats per minute.

When the FFT estimate is incompatible with the video duration, CCVC uses
normalized autocorrelation over the lag range corresponding to the same
heart-rate interval:
\begin{equation}
\begin{aligned}
\rho(\ell)
&=
\frac{
\left\langle
s^{\mathrm{per}}_{\ell:T},
s^{\mathrm{per}}_{0:T-\ell}
\right\rangle
}{
\left\|s^{\mathrm{per}}_{\ell:T}\right\|_2
\left\|s^{\mathrm{per}}_{0:T-\ell}\right\|_2+\varepsilon
},\\
\tau_{\mathrm{ACF}}
&=
\arg\max_{\ell\in\Lambda_{\mathrm{HR}}}\rho(\ell),
\end{aligned}
\end{equation}
where $\Lambda_{\mathrm{HR}}$ is the set of candidate temporal lags
corresponding to heart rates between $40$ and $180$ bpm. CCVC uses the FFT-based estimate when it is compatible with the video duration and uses $\tau_{\mathrm{ACF}}$ otherwise.

\paragraph{Landmark Filtering.}
The estimated period partitions the video into approximate cardiac cycles.
Within each interval, the prominent maximum and minimum of $s^I$ are matched
to their nearest zero crossings of $s^\Delta$. A landmark pair is retained
only when the two crossings are distinct and have opposite crossing
directions. Intervals without a valid pair are discarded. Duplicate
detections are subsequently removed, and a minimum temporal separation is
enforced before the landmarks are sorted into $\mathcal{E}$.

\subsection{Complete CCVC Algorithm}
Algorithm~\ref{alg:ccvc} summarizes the complete procedure from dual-signal
extraction to cardiac cycle view construction.

\begin{algorithm}[!t]
\caption{Cardiac Cycle View Construction (CCVC)}
\label{alg:ccvc}
\begin{algorithmic}[1]
\REQUIRE Video $V=\{I_t\}_{t=0}^{T-1}$, frame rate $F$, view length $L$,
stride $q$, heart-rate bounds $(\mathrm{HR}_{\min},\mathrm{HR}_{\max})$,
median window $w_{\mathrm{med}}$, minimum landmark gap $\delta$
\ENSURE Cycle-view set $\mathcal{C}(V)=\{X_m\}_{m=1}^{M}$

\STATE $\bar I_t\leftarrow\operatorname{Med}_{w_{\mathrm{med}}}\!\bigl(\operatorname{gray}(I_t)\bigr)$
for $t=0,\ldots,T-1$
\STATE $(s^{I},s^{\Delta})\leftarrow$ Eq.~(\ref{eq:dual_signal});\;
$s_{0}^{\Delta}\leftarrow s_{1}^{\Delta}$
\STATE $\mathcal{F}_{\mathrm{HR}}\leftarrow
[\mathrm{HR}_{\min}/60,\mathrm{HR}_{\max}/60]$
\STATE $s^{I}\leftarrow\operatorname{Smooth}(s^{I})$;\;
$s^{\Delta}\leftarrow\operatorname{BP}_{\mathcal{F}_{\mathrm{HR}}}(s^{\Delta})$
\STATE $s^{\mathrm{per}}\leftarrow\tfrac{1}{2}\bigl[z(s^{I})+z(s^{\Delta})\bigr]$
\STATE $f^{\star}\leftarrow
\arg\max_{f\in\mathcal{F}_{\mathrm{HR}}}|\widehat{s}^{\mathrm{per}}(f)|$;\;
$\tau\leftarrow\operatorname{round}(F/f^{\star})$
\STATE $\tau_{\min}\leftarrow\operatorname{round}(F\cdot 60/\mathrm{HR}_{\max})$;\;
$\tau_{\max}\leftarrow\operatorname{round}(F\cdot 60/\mathrm{HR}_{\min})$;\;
$\Lambda_{\mathrm{HR}}\leftarrow[\tau_{\min},\tau_{\max}]$
\STATE $\rho(\ell)\leftarrow
\dfrac{\langle s^{\mathrm{per}}_{t+\ell},s^{\mathrm{per}}_{t}\rangle_{t}}
{\|s^{\mathrm{per}}_{t+\ell}\|_{2}\|s^{\mathrm{per}}_{t}\|_{2}+\varepsilon}$
\IF{$\tau\notin[2,\lfloor T/2\rfloor]$}
    \STATE $\tau\leftarrow\arg\max_{\ell\in\Lambda_{\mathrm{HR}}}\rho(\ell)$
\ENDIF

\STATE $\mathcal{I}_k\leftarrow\bigl[k\tau,\min((k+1)\tau,T)\bigr)$
for $k=0,\ldots,\lceil T/\tau\rceil-1$
\STATE $\mathcal{E}\leftarrow\emptyset$
\FOR{each $\mathcal{I}_k$}
    \STATE $\mathcal{Z}_k\leftarrow
    \{t\mid t,t+1\in\mathcal{I}_k,\,
    s_t^{\Delta}s_{t+1}^{\Delta}\le 0\}$
    \STATE $\operatorname{dir}(z)\leftarrow
    \operatorname{sign}(s_{z+1}^{\Delta}-s_z^{\Delta})$
    for all $z\in\mathcal{Z}_k$
    \STATE $t_k^{\max}\leftarrow\arg\max_{t\in\mathcal{I}_k}s_t^{I}$;\;
    $t_k^{\min}\leftarrow\arg\min_{t\in\mathcal{I}_k}s_t^{I}$
    \STATE $e_k^{+}\leftarrow
    \arg\min_{z\in\mathcal{Z}_k}|z-t_k^{\max}|$;\;
    $e_k^{-}\leftarrow
    \arg\min_{z\in\mathcal{Z}_k}|z-t_k^{\min}|$
    \IF{$\mathcal{Z}_k\neq\emptyset$ and
    $e_k^{+}\neq e_k^{-}$ and
    $\operatorname{dir}(e_k^{+})\operatorname{dir}(e_k^{-})<0$}
        \STATE $\mathcal{E}\leftarrow\mathcal{E}\cup\{e_k^{+},e_k^{-}\}$
    \ENDIF
\ENDFOR

\STATE $\mathcal{E}\leftarrow\operatorname{sort}(\mathcal{E})$;\;
$\widetilde{\mathcal{E}}\leftarrow\emptyset$;\; $e_{\mathrm{prev}}\leftarrow-\infty$
\FOR{$e\in\mathcal{E}$}
    \IF{$e-e_{\mathrm{prev}}\ge\delta$}
        \STATE $\widetilde{\mathcal{E}}\leftarrow\widetilde{\mathcal{E}}\cup\{e\}$;\;
        $e_{\mathrm{prev}}\leftarrow e$
    \ENDIF
\ENDFOR
\STATE $\mathcal{E}\leftarrow\widetilde{\mathcal{E}}$
\STATE $\mathcal{C}(V)\leftarrow\emptyset$;\;
$a_{\max}\leftarrow T-1-q(L-1)$
\FOR{each adjacent pair $(e_j,e_{j+1})$ in $\mathcal{E}$}
    \STATE $c_j\leftarrow\lfloor(e_j+e_{j+1})/2\rfloor$
    \STATE $a_j\leftarrow\operatorname{clip}_{[0,a_{\max}]}\!\bigl(
    c_j-\lfloor q(L-1)/2\rfloor\bigr)$
    \STATE $X_j\leftarrow\{I_{a_j+q\ell}\}_{\ell=0}^{L-1}$
    \STATE $\mathcal{C}(V)\leftarrow\mathcal{C}(V)\cup\{X_j\}$
\ENDFOR
\RETURN $\mathcal{C}(V)$
\end{algorithmic}
\end{algorithm}

\section{Detailed Specification of VPPR}

This section provides the complete procedures for constructing the
volume-conditioned prototype pair bank and routing a query over the
resulting local regressors. Because EDV spans a wide range and has a highly
skewed distribution, we use log-EDV to reduce this skewness and make scale
comparisons less sensitive to absolute ventricular size. 
For each training case $i$, we define its natural log-EDV
$v_i=\log(\mathrm{EDV}_i)$ and its standardized value
$\tilde v_i=(v_i-\mu_v)/\sigma_v$, where $\mu_v$ and $\sigma_v$ are computed
from the training set. The $S$ EDV quantile bins are formed using $v_i$, and
$\delta_v$ constrains the raw log-EDV difference $|v^L-v^R|$. In
implementation, the EDV head and EDV-conditioned soft routing operate on the
standardized scale $\tilde v_i$ for optimization stability.
Since clinical EDV values are unavailable on EchoNet-Pediatric, we estimate
training EDV from the expert ED contour using the single-plane area--length
method $\mathrm{EDV} = 8A^2/(3\pi L_{\mathrm{LV}})$~\cite{ASEChamberQuantification}, where
$A$ and $L_{\mathrm{LV}}$ denote the LV cavity area and long-axis length.

\subsection{Prototype Pair Bank Construction}
Throughout this section, $\log(\cdot)$ denotes the natural logarithm. For
each EDV bin $\mathcal B_s$, let
$r_s^{\min}=\min_{i\in\mathcal B_s}r_i$ and
$r_s^{\max}=\max_{i\in\mathcal B_s}r_i$. The $R$ pair-midpoint targets are
uniformly placed over
\begin{equation}
\left[
\max\left(r_s^{\min}+\frac{\Delta_r}{2},\frac{\Delta_r}{2}\right),
\;
\min\left(r_s^{\max}-\frac{\Delta_r}{2},
1-\frac{\Delta_r}{2}\right)
\right].
\end{equation}
Thus, the admissible ratio range is determined separately within each EDV
bin rather than over the full training set. For each endpoint target, the
search is restricted to the 256 cases with the closest residual-volume
ratios. If no endpoint pair satisfies $\delta_v$, the tolerance is
successively multiplied by $1.5$ until a feasible pair is found; bank
construction terminates if no pair is found before the tolerance exceeds
$1.5$. No relaxation was required for the reported $8\times8$ bank.
A training case may occur in multiple prototype pairs, but the two endpoints
within one pair must be distinct.

For each selected endpoint video $i$, we use one deterministic prototype
view rather than averaging all cycle views. Given the temporally ordered set
$\mathcal C(V_i)=\{X_{i,m}\}_{m=1}^{M_i}$, its middle view is selected as
\begin{equation}
m_i^\star=\left\lfloor\frac{M_i}{2}\right\rfloor+1,
\qquad
p_i=\operatorname{norm}
\left(g_\theta(f_\psi(X_{i,m_i^\star}))\right).
\end{equation}

Algorithm~\ref{alg:vppr_bank} details the construction of the structured
real-case prototype pair bank.

\begin{algorithm}[t]
\caption{Prototype Pair Bank Construction}
\label{alg:vppr_bank}
\begin{algorithmic}[1]
\REQUIRE Training cases $\mathcal D$, EDV bins $S$, ratio targets $R$,
target gap $\Delta_r$, tolerance $\delta_v$
\ENSURE Prototype pair bank $\mathcal P$

\STATE Compute $(v_i,\tilde v_i,r_i)$ for every case $i\in\mathcal D$
\STATE Partition the cases into $S$ quantile bins
$\{\mathcal B_s\}_{s=1}^{S}$ according to $v_i$
\STATE $\mathcal P\leftarrow\emptyset$

\FOR{$s=1,\ldots,S$}
\STATE Place $R$ midpoint targets $\{c_{s,j}\}_{j=1}^{R}$ uniformly over
$\bigl[\max(r_s^{\min}+\Delta_r/2,\,\Delta_r/2),\,
  \min(r_s^{\max}-\Delta_r/2,\,1-\Delta_r/2)\bigr]$
    \FOR{$j=1,\ldots,R$}
        \STATE $t_{s,j}^{L}\leftarrow c_{s,j}-\Delta_r/2$;\quad
        $t_{s,j}^{R}\leftarrow c_{s,j}+\Delta_r/2$
        \STATE Select $(i^L,i^R)\in\mathcal B_s^2$ minimizing
        \[
        (r_{i^L}-t_{s,j}^{L})^2+(r_{i^R}-t_{s,j}^{R})^2
        \]
        \STATE \hspace{\algorithmicindent}subject to
        $i^L\neq i^R$, $r_{i^L}<r_{i^R}$, and
        $|v_{i^L}-v_{i^R}|\leq\delta_v$
        \STATE Encode the middle cycle views of $i^L$ and $i^R$ to obtain
        $p_{s,j}^{L}$ and $p_{s,j}^{R}$
        \STATE Append
        $\bigl((p_{s,j}^{L},r_{i^L},\tilde v_{i^L}),
        (p_{s,j}^{R},r_{i^R},\tilde v_{i^R})\bigr)$ to $\mathcal P$
    \ENDFOR
\ENDFOR
\RETURN $\mathcal P$ containing $K=SR$ pairs
\end{algorithmic}
\end{algorithm}

\subsection{Prototype Pair Routing and Prediction}
Algorithm~\ref{alg:vppr_routing} summarizes prototype pair interpolation,
EDV-conditioned soft routing, and prediction aggregation.

\begin{algorithm}[!t]
\caption{EDV-Conditioned Prototype-Pair Routing and Prediction}
\label{alg:vppr_routing}
\begin{algorithmic}[1]
\REQUIRE Cycle views $\mathcal C(V)=\{X_m\}_{m=1}^{M}$,
prototype bank $\mathcal P=\{\mathcal P_k\}_{k=1}^{K}$
\ENSURE LVEF prediction $\widehat y$

\FOR{$k=1,\ldots,K$}
    \STATE $a_k\leftarrow p_k^R-p_k^L$
    \STATE $v_k\leftarrow(v_k^L+v_k^R)/2$
\ENDFOR

\FOR{$m=1,\ldots,M$}
    \STATE $h_m\leftarrow f_{\psi}(X_m)\in\mathbb{R}^{768}$
    \STATE $z_m\leftarrow
    \operatorname{norm}(g_{\theta}(h_m))\in\mathbb{R}^{256}$
    \STATE $\widehat v_m\leftarrow q_{\phi}(h_m)\in\mathbb{R}$

    \FOR{$k=1,\ldots,K$}
        \STATE $\alpha_{mk}\leftarrow
        \dfrac{(z_m-p_k^L)^\top a_k}
        {\max(\|a_k\|_2^2,\varepsilon)}$

        \STATE $\widetilde{\alpha}_{mk}\leftarrow\operatorname{clip}(\alpha_{mk}, 0, 1)$
        \STATE $\widehat r_{mk}\leftarrow
        r_k^L+\widetilde{\alpha}_{mk}(r_k^R-r_k^L)$
        \STATE $d_{mk}\leftarrow
        \|z_m-p_k^L-\alpha_{mk}a_k\|_2^2$
        \STATE $\ell_{mk}\leftarrow
        -\dfrac{d_{mk}}{\tau_f}
        -\lambda_v\dfrac{(\widehat v_m-v_k)^2}{\tau_v}$
    \ENDFOR

    \STATE $\{w_{mk}\}_{k=1}^{K}\leftarrow
    \operatorname{softmax}_{k}
    \bigl(\{\ell_{mk}\}_{k=1}^{K}\bigr)$
    \STATE $\widehat r_m\leftarrow
    \sum_{k=1}^{K}w_{mk}\widehat r_{mk}$
\ENDFOR

\STATE $\widehat r\leftarrow
M^{-1}\sum_{m=1}^{M}\widehat r_m$
\STATE $\widehat y\leftarrow100(1-\widehat r)$
\RETURN $\widehat y$
\end{algorithmic}
\end{algorithm}

\section{Additional Experimental Setup}

\subsection{Evaluation Metrics}

Let $y_i$ and $\widehat{y}_i$ denote the ground-truth and predicted LVEF,
respectively, for the $i$-th video, and let $N$ be the number of evaluated
videos. We evaluate LVEF estimation using mean absolute error (MAE), root mean
squared error (RMSE), mean absolute percentage error (MAPE), and the
coefficient of determination ($R^2$).

MAE measures the average absolute deviation between the predicted and
ground-truth LVEF:
\begin{equation}
    \mathrm{MAE}
    =
    \frac{1}{N}
    \sum_{i=1}^{N}
    \left|
    \widehat{y}_i-y_i
    \right|.
\end{equation}
RMSE is defined as
\begin{equation}
    \mathrm{RMSE}
    =
    \sqrt{
    \frac{1}{N}
    \sum_{i=1}^{N}
    \left(
    \widehat{y}_i-y_i
    \right)^2
    },
\end{equation}
which places greater emphasis on larger prediction errors than MAE. Both MAE
and RMSE are reported in LVEF percentage points.

MAPE measures the absolute prediction error relative to the ground-truth
LVEF:
\begin{equation}
    \mathrm{MAPE}
    =
    \frac{100}{N}
    \sum_{i=1}^{N}
    \frac{
    \left|
    \widehat{y}_i-y_i
    \right|
    }{
    \left|y_i\right|
    }.
\end{equation}
MAPE is reported as a percentage. Because the absolute error is normalized by
the ground-truth value, MAPE places greater relative emphasis on cases with
lower LVEF.

$R^2$ measures how well the predictions capture the variation in
LVEF across cases:
\begin{equation}
    R^2
    =
    1
    -
    \frac{
    \sum_{i=1}^{N}
    \left(
    y_i-\widehat{y}_i
    \right)^2
    }{
    \sum_{i=1}^{N}
    \left(
    y_i-\overline{y}
    \right)^2
    },
    \qquad
    \overline{y}
    =
    \frac{1}{N}
    \sum_{i=1}^{N}y_i.
\end{equation}
Lower MAE, RMSE, and MAPE indicate better accuracy, whereas a
higher $R^2$ indicates better agreement with the variation in ground-truth
LVEF.

\subsection{Top-\texorpdfstring{$K$}{K} Evidence Alignment}

We use three task-specific metrics to assess whether the evidence receiving
the largest routing weights is physiologically compatible with the query.
For each query, the top-5 evidence is aggregated using its normalized routing
weights. EF-Align@5 and EDV-Align@5 measure the mean absolute gaps between
the query and the aggregated evidence in EF and EDV, respectively, while
EDV-Corr@5 measures their Pearson correlation in log-EDV across test cases.
Lower alignment errors and a higher EDV-Corr@5 indicate better physiological
compatibility.

\subsection{Implementation Details}

Table~\ref{tab:additional_hyperparameters} summarizes the architecture,
optimization settings, and default hyperparameters of CyclePair-EF.

\begin{table}[t]
    \centering
    \small
    \setlength{\tabcolsep}{3pt}
    \renewcommand{\arraystretch}{1.03}

    \begin{tabularx}{0.80\textwidth}{@{}
        >{\raggedright\arraybackslash}p{6.5cm}
        >{\raggedright\arraybackslash}X
        @{}}
        \toprule
        Setting & Value \\
        \midrule

        \multicolumn{2}{@{}l}{\textit{Representation and cycle views}} \\
        Projector
            & Linear$(768,256)$ \\
        EDV head
            & Linear$(768,1)$ \\
        Temporal window length
            & $64$ \\
        Temporal stride $q$
            & $4$ \\
        Cycle-view length $L$
            & $16$ \\

        \midrule
        \multicolumn{2}{@{}l}{\textit{Prototype-pair bank}} \\
        Bank resolution
            & $S\times R=8\times8$ \\
        No. of prototype pairs
            & $K=SR=64$ \\
        Target ratio gap $\Delta_r$
            & $0.12$ \\
        Log-EDV tolerance $\delta_v$
            & $0.10$ \\

        \midrule
        \multicolumn{2}{@{}l}{\textit{Routing and synchronization}} \\
        Feature-discrepancy temperature $\tau_f$
            & $0.12$ \\
        EDV-discrepancy temperature $\tau_v$
            & $0.50$ \\
        EDV routing weight $\lambda_v$
            & $0.25$ \\
        EMA momentum $\beta$
            & $0.90$ \\

        \midrule
        \multicolumn{2}{@{}l}{\textit{Optimization}} \\
        Loss weights $(\lambda_1,\lambda_2,\lambda_3)$
            & $(1,\,0.005,\,0.002)$ \\
        Ratio-aware temperature $\tau_y$
            & $0.08$ \\
        Optimizer
            & AdamW \\
        Backbone learning rate
            & $1{\times}10^{-5}$ \\
        Projector and head learning rate
            & $3{\times}10^{-5}$ \\
        Weight decay
            & $1{\times}10^{-4}$ \\
        Batch size
            & $20$ \\
        Maximum epochs
            & $25$ \\
        Early stopping patience
            & $10$ \\
        \bottomrule
    \end{tabularx}

    \caption{
    Implementation details and hyperparameter settings for CyclePair-EF.
    }
    \label{tab:additional_hyperparameters}
\end{table}

\section{Additional Experimental Results}
\subsection{Additional Ablation Studies}

\begin{table}[!t]
    \centering
    \small
    \begin{tabularx}{\textwidth}{@{}
        >{\centering\arraybackslash}p{1.35cm}
        >{\centering\arraybackslash}p{1.35cm}
        >{\centering\arraybackslash}p{1.2cm}
        *{8}{>{\centering\arraybackslash}X}
        @{}}
        \toprule
\multirow{2}{*}{%
    \raisebox{-0.75\baselineskip}{%
        \shortstack[c]{Window\\length}}}
& \multirow{2}{*}{%
    \raisebox{-0.75\baselineskip}{%
        \shortstack[c]{Temporal\\stride}}}
& \multirow{2}{*}{%
    \raisebox{-0.75\baselineskip}{%
        \shortstack[c]{Input\\frames}}}
        & \multicolumn{4}{c}{EchoNet-Dynamic}
        & \multicolumn{4}{c}{EchoNet-Pediatric} \\
        \cmidrule(lr){4-7}
        \cmidrule(lr){8-11}
        &
        &
        &
        \mbox{MAE $\downarrow$}
        & \mbox{RMSE $\downarrow$}
        & \shortstack[c]{MAPE\\(\%) $\downarrow$}
        & \mbox{$R^2 \uparrow$}
        & \mbox{MAE $\downarrow$}
        & \mbox{RMSE $\downarrow$}
        & \shortstack[c]{MAPE\\(\%) $\downarrow$}
        & \mbox{$R^2 \uparrow$} \\
        \midrule
        32 & 2 & 16
            & 3.87 & 5.15 & 8.34 & 0.82
            & 3.92 & 5.41 & 8.15 & 0.78 \\
        48 & 3 & 16
            & 3.70 & 4.84 & 7.80 & 0.84
            & 3.93 & 5.45 & 8.13 & 0.78 \\
        64 & 4 & 16
            & \textbf{3.65} & \textbf{4.79} & \textbf{7.62} & \textbf{0.85}
            & \textbf{3.86} & \textbf{5.34} & \textbf{8.11} & \textbf{0.79} \\
        96 & 6 & 16
            & 3.81 & 4.97 & 8.10 & 0.83
            & 4.05 & 5.54 & 8.41 & 0.77 \\

        \bottomrule
    \end{tabularx}
    \caption{
    Ablation of temporal sampling frequency. All configurations generate
    16-frame inputs by varying the temporal window length and sampling stride.
    }
    \label{tab:temporal_sampling_ablation}
\end{table}

\paragraph{Effect of Temporal Sampling Frequency.}
We investigate the effect of temporal sampling frequency while keeping the
number of input frames fixed at 16. Specifically, we vary the temporal window
length and sampling stride using four configurations:
$(32,2)$, $(48,3)$, $(64,4)$, and $(96,6)$, where each tuple denotes the
window length and temporal stride, respectively. All other model components
and training settings are kept unchanged. Results on EchoNet-Dynamic and
EchoNet-Pediatric are reported in Table~\ref{tab:temporal_sampling_ablation}.

\paragraph{ED/ES Localization on EchoNet-Dynamic and EchoNet-Pediatric.}
Although CCVC is designed to construct cycle-aligned views rather than
localize semantic cardiac phases, we evaluate its motion landmarks against
annotated ED/ES frames as a proxy for temporal-anchor quality. Frame MAE is the mean absolute difference in frame index between each
annotated ED/ES frame and its localized counterpart; for CCVC, the nearest
motion landmark is used. Time MAE converts each frame error using the
corresponding video frame rate $F_i$, i.e.,
$1000|\widehat t_i-t_i|/F_i$ milliseconds, before averaging. As shown in
Table~\ref{tab:phase_localization_appendix}, CCVC substantially reduces both
frame and time errors compared with the training-free DDSB on
EchoNet-Dynamic. We further apply the same CCVC configuration directly to
EchoNet-Pediatric without pediatric-specific training or adaptation. Under
this domain shift, CCVC achieves ED/ES frame errors of $6.97/5.97$ and time
errors of $129.71/106.06$\,ms, outperforming DDSB and the directly
transferred UVT and MultiBeat-PD models. LMP and segmentation-based
localization attain lower errors, but require learned localization models or
LV-mask supervision. Overall, CCVC provides reliable temporal landmarks
across adult and pediatric datasets without additional supervision or
domain-specific training.

\begin{table}[t]
    \centering
    \setlength{\tabcolsep}{6pt}
    \renewcommand{\arraystretch}{1.05}

    \begin{tabularx}{\textwidth}{@{}
        >{\raggedright\arraybackslash}p{2.5cm}
        >{\centering\arraybackslash}p{1.25cm}
        *{8}{>{\centering\arraybackslash}X}
        @{}}
        \toprule
        \multirow{3}{*}{%
            \raisebox{-0.5\baselineskip}{Method}}
        & \multirow{3}{*}{%
            \raisebox{-0.5\baselineskip}{Labels}}
        & \multicolumn{4}{c}{EchoNet-Dynamic}
        & \multicolumn{4}{c}{EchoNet-Pediatric} \\
        \cmidrule(lr){3-6}
        \cmidrule(lr){7-10}
        &
        & \multicolumn{2}{c}{Frame MAE}
        & \multicolumn{2}{c}{Time MAE (ms)}
        & \multicolumn{2}{c}{Frame MAE}
        & \multicolumn{2}{c}{Time MAE (ms)} \\
        \cmidrule(lr){3-4}
        \cmidrule(lr){5-6}
        \cmidrule(lr){7-8}
        \cmidrule(lr){9-10}
        &
        & ED $\downarrow$ & ES $\downarrow$
        & ED $\downarrow$ & ES $\downarrow$
        & ED $\downarrow$ & ES $\downarrow$
        & ED $\downarrow$ & ES $\downarrow$ \\
        \midrule

        \multicolumn{10}{@{}l}{\textit{Learning-based methods}} \\

        UVT~\cite{reynaud2021ultrasound}
            & ED/ES
            & 3.21 & 4.01 & 62.71 & 78.79
            & 16.01 & 18.73 & 290.48 & 342.70 \\

        MultiBeat-PD~\cite{lane2021multibeat}
            & ED/ES
            & 2.76 & 3.80 & 54.27 & 74.20
            & 11.31 & 6.98 & 198.32 & 123.24 \\

        LMP~\cite{yang2025latent}
            & None
            & 2.99 & 2.03 & 58.69 & 39.97
            & 5.08 & 4.14 & 90.79 & 73.68 \\

        EchoNet Seg.~\cite{ouyang2020video}
            & LV mask
            & 3.36 & 3.40 & 65.85 & 66.40
            & 4.51 & 4.04 & 86.40 & 74.58 \\

        \midrule
        \multicolumn{10}{@{}l}{\textit{Training-free methods}} \\

        DDSB~\cite{bu2024ddsb}
            & None
            & 4.17 & 6.17 & 82.25 & 120.52
            & 31.91 & 28.38 & 561.86 & 516.82 \\

        \rowcolor{rowhl} \textbf{CCVC (Ours)}
            & None
            & \textbf{3.68} & \textbf{3.31}
            & \textbf{72.47} & \textbf{65.20}
            & \textbf{6.97} & \textbf{5.97}
            & \textbf{129.71} & \textbf{106.06} \\

        \bottomrule
    \end{tabularx}

    \caption{
        ED/ES localization on EchoNet-Dynamic and EchoNet-Pediatric.
        Errors are reported as frame and time MAE. Bold values indicate
        the best training-free results.
    }
    \label{tab:phase_localization_appendix}
\end{table}

\paragraph{Sensitivity to Prototype-Pair Bank Construction.}
Table~\ref{tab:prototype_bank_sensitivity} evaluates single-factor
sensitivity to the total bank size $K$, grid allocation $S\times R$,
EDV endpoint tolerance $\delta_v$, and target ratio gap $\Delta_r$.
Across all varied configurations, performance remains stable with small
MAE variations, while the default configuration
($K=64$, $S\times R=8\times8$, $\delta_v=0.10$, $\Delta_r=0.12$) achieves
the best overall trade-off across metrics.

\begin{table}[t]
    \centering
    \small
    \setlength{\tabcolsep}{6pt}

    \begin{tabularx}{0.80\textwidth}{@{}Xlcccc@{}}
        \toprule
        Factor
        & Setting
        & MAE $\downarrow$
        & RMSE $\downarrow$
        & MAPE (\%) $\downarrow$
        & $R^2 \uparrow$ \\
        \midrule
        \multicolumn{2}{@{}l}{\textbf{Default}}
            & \textbf{3.65} & 4.79 & \textbf{7.62} & \textbf{0.85} \\
        \midrule
        \multirow{2}{*}{Bank size $K$}
            & $32\,(8{\times}4)$  & 3.69 & 4.82 & 7.76 & 0.84 \\
            & $128\,(8{\times}16)$ & 3.68 & 4.80 & 7.73 & \textbf{0.85} \\
        \midrule
        \multirow{2}{*}{Grid $S{\times}R$}
            & $4{\times}16$ & 3.68 & 4.80 & 7.68 & \textbf{0.85} \\
            & $16{\times}4$ & 3.68 & 4.82 & 7.73 & 0.84 \\
        \midrule
        \multirow{2}{*}{EDV tol. $\delta_v$}
            & $0.20$ & 3.66 & 4.79 & 7.65 & \textbf{0.85} \\
            & $0.30$ & 3.66 & 4.79 & 7.66 & \textbf{0.85} \\
        \midrule
        \multirow{2}{*}{Ratio gap $\Delta_r$}
            & $0.06$ & 3.68 & 4.80 & 7.69 & \textbf{0.85} \\
            & $0.18$ & 3.66 & \textbf{4.78} & 7.65 & \textbf{0.85} \\
        \bottomrule
    \end{tabularx}
    \caption{
        Sensitivity to prototype-pair bank construction on EchoNet-Dynamic.
        Default configuration: $K=64$, $S\times R=8\times8$,
        $\delta_v=0.10$, and $\Delta_r=0.12$. Each subsequent row varies a
        single factor while holding the others fixed.
    }
    \label{tab:prototype_bank_sensitivity}
\end{table}

\paragraph{Effect of Real-Anchor Synchronization.}
Table~\ref{tab:ema_sensitivity} studies how real-case anchors are synchronized
with the evolving representation space. Keeping the anchors fixed prevents
them from tracking encoder updates, whereas hard refresh directly replaces
their representations and leads to unstable performance. EMA provides a
smoother update mechanism, with $\beta=0.9$ achieving the best performance
among the evaluated settings. This demonstrates the importance of gradually
adapting real-case anchors while preserving their stability during training.

\begin{table}[t]
    \centering
    \small
    \setlength{\tabcolsep}{3pt}

    \begin{tabularx}{0.80\textwidth}{@{}Xcccc@{}}
        \toprule
        Anchor update
        & MAE $\downarrow$
        & RMSE $\downarrow$
        & MAPE (\%) $\downarrow$
        & $R^2 \uparrow$ \\
        \midrule
        No synchronization     & 3.68 & 4.82 & 7.78 & 0.84 \\
        Hard refresh ($\beta=0$) & 3.78 & 4.90 & 7.84 & 0.84 \\
        EMA ($\beta=0.5$)      & 3.72 & 4.83 & 7.78 & 0.84 \\
        EMA ($\beta=0.7$)      & 3.71 & 4.82 & 7.71 & 0.84 \\
        EMA ($\beta=0.9$)      & \textbf{3.65} & \textbf{4.79} & \textbf{7.62} & \textbf{0.85} \\
        \bottomrule
    \end{tabularx}
    \caption{
    Sensitivity to the EMA momentum used for real-anchor synchronization
    on EchoNet-Dynamic.
    }
    \label{tab:ema_sensitivity}
\end{table}

\begin{figure}[t]
    \centering
    \includegraphics[width=0.56\textwidth]{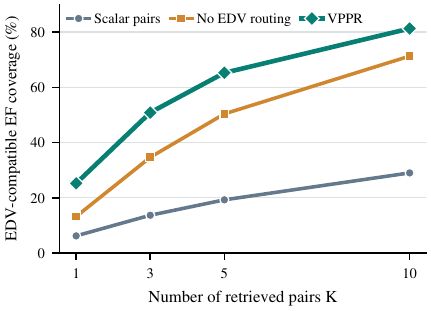}
    \caption{
        EDV-compatible EF coverage among the top-$k$ retrieved prototype
        pairs on EchoNet-Dynamic.
    }
    \label{fig:conditional_quality}
\end{figure}

\paragraph{Conditional Quality of Retrieved Prototype Pairs.}
We further evaluate whether the retrieved prototype pairs are compatible with
the query in both ventricular function and end-diastolic scale. We define
EDV-compatible EF coverage as the proportion of queries for which at least
one of the top-$k$ pairs contains the ground-truth LVEF within its endpoint
interval while both endpoints remain within $0.20$ natural-log EDV units of the query. As shown in
Fig.~\ref{fig:conditional_quality}, at $k=5$, VPPR increases coverage from
$19.3\%$ with scalar prototype pairs and $50.4\%$ with the EDV-structured
bank without volume routing to $65.3\%$. The compared variants maintain
similar pair-interval widths of approximately $12.1$ LVEF points. These
results show that EDV-based bank construction improves the available
scale-compatible evidence, while volume-conditioned routing further
prioritizes pairs relevant to each query.

\subsection{Model Complexity and Inference Efficiency}

Table~\ref{tab:efficiency_comparison} compares the model complexity and
inference efficiency of all evaluated methods. CyclePair-EF exhibits moderate
complexity, requiring $34.83$M parameters and $64.46$ GFLOPs per view, substantially
less than larger models such as Echo-Vision-FM and EchoJEPA-L. Moreover, despite processing multiple cycle-aligned views, CyclePair-EF
requires only $64.51$\,ms of inference time per video, substantially lower than that of dense sliding-window methods such as
EchoNet-Dynamic. This supports practical LVEF assessment from echocardiographic videos containing multiple cardiac cycles.

\begin{table}[t]
    \centering
    \small
    \setlength{\tabcolsep}{4pt}
    \renewcommand{\arraystretch}{1.05}

    \begin{tabularx}{0.80\textwidth}{@{}Xccc@{}}
        \toprule
        Method
        & \shortstack{Params\\(M)}
        & \shortstack{GFLOPs\\(/view)}
        & \shortstack{Latency\\(ms/video)} \\
        \midrule

        EchoNet-Dynamic
            & 31.30 & 81.29 & 402.23 \\
        EchoCoTr-S
            & 21.20 & 19.61 & 4.53 \\
        EchoGraphs
            & 1.76 & 12.99 & 7.66 \\
        CoReEcho
            & 21.46 & 19.61 & 10.16 \\
        Echo-E$^3$Net
            & 1.51 & 10.00 & 25.47 \\
        ProtoEFNet
            & 8.05 & 153.27 & 28.83 \\
        MCSDR
            & 22.14 & 17.22 & 9.75 \\
        EchoPrime-FT
            & 35.42 & 64.46 & 35.18 \\
        PanEcho-FT
            & 42.02 & 71.74 & 32.07 \\
        EchoCardMAE
            & 21.44 & 56.26 & 34.14 \\
        Echo-Vision-FM
            & 212.98 & 194.09 & 18.78 \\
        EchoJEPA-L-FT
            & 303.89 & 126.65 & 40.22 \\
            
        \rowcolor{rowhl} \textbf{CyclePair-EF (Ours)}
            & 34.83
            & 64.46
            & 64.51 \\

        \bottomrule
    \end{tabularx}
    \caption{
        Model complexity and inference efficiency. Parameters denote the total
        model size, GFLOPs are measured for a single input view, and latency
        measures the inference time per input video.
    }
    \label{tab:efficiency_comparison}

\end{table}

\subsection{Foundation-Model Adaptation for LVEF Estimation}

To assess CyclePair-EF across different pretrained echocardiographic
representations, we integrate CCVC and VPPR with
EchoCLIP~\cite{christensen2024vision},
PanEcho~\cite{holste2024panecho},
EchoJEPA-L~\cite{munim2026echojepa}, and
EchoPrime~\cite{vukadinovic2024echoprime}. All encoders are fine-tuned
end-to-end. We retain the native input preprocessing of each encoder and map
its output representation
$h_m\in\mathbb{R}^{d_b}$ to the 256-dimensional prototype space using
a backbone-specific trainable projector. The EDV head operates directly on
$h_m$. Because the feature spaces differ across encoders, prototype
representations are separately encoded and synchronized for each backbone;
prototype features are not shared across models.
For each encoder, we compare CyclePair-EF with end-to-end fine-tuning using a
direct LVEF regression head.
As shown in Table~\ref{tab:fm_adaptation}, CyclePair-EF improves all four
metrics for all four pretrained encoders, reducing MAE by $0.11$--$0.50$ and
improving $R^2$ by $0.01$--$0.07$.
These results show that the benefits of CCVC and VPPR
extend across different pretrained echocardiographic encoders.

\begin{table}[!t]
    \centering
    \small
    \setlength{\tabcolsep}{6pt}

    \begin{tabularx}{0.80\textwidth}{@{}Xcccc@{}}
        \toprule
        Method
        & MAE $\downarrow$
        & RMSE $\downarrow$
        & MAPE (\%) $\downarrow$
        & $R^2 \uparrow$ \\
        \midrule
    \multicolumn{5}{@{}l}{\textit{EchoCLIP}} \\
    Direct FT & 5.28 & 7.12 & 11.64 & 0.66 \\
    \rowcolor{rowhl} \textbf{+ CyclePair-EF} & \textbf{5.05} & \textbf{6.86} & \textbf{11.15} & \textbf{0.69} \\
    \midrule
    \multicolumn{5}{@{}l}{\textit{PanEcho}} \\
    Direct FT & 4.56 & 6.20 & 10.07 & 0.74 \\
    \rowcolor{rowhl} \textbf{+ CyclePair-EF} & \textbf{4.06} & \textbf{5.36} & \textbf{8.54} & \textbf{0.81} \\
    \midrule
    \multicolumn{5}{@{}l}{\textit{EchoJEPA-L}} \\
    Direct FT & 4.35 & 5.81 & 8.98 & 0.77 \\
    \rowcolor{rowhl} \textbf{+ CyclePair-EF} & \textbf{4.04} & \textbf{5.30} & \textbf{8.44} & \textbf{0.81} \\
    \midrule
    \multicolumn{5}{@{}l}{\textit{EchoPrime}} \\
    Direct FT & 3.76 & 4.95 & 7.86 & 0.84 \\
    \rowcolor{rowhl} \textbf{+ CyclePair-EF} & \textbf{3.65} & \textbf{4.79} & \textbf{7.62} & \textbf{0.85} \\
        \bottomrule
    \end{tabularx}

    \caption{
    Adaptation of pretrained echocardiography models to LVEF estimation on
    EchoNet-Dynamic. Direct FT uses an end-to-end fine-tuned regression head.
    Bold values indicate the better result for each encoder.
    }
    \label{tab:fm_adaptation}
\end{table}

\begin{figure}[t]
    \centering
    \includegraphics[width=0.96\textwidth]{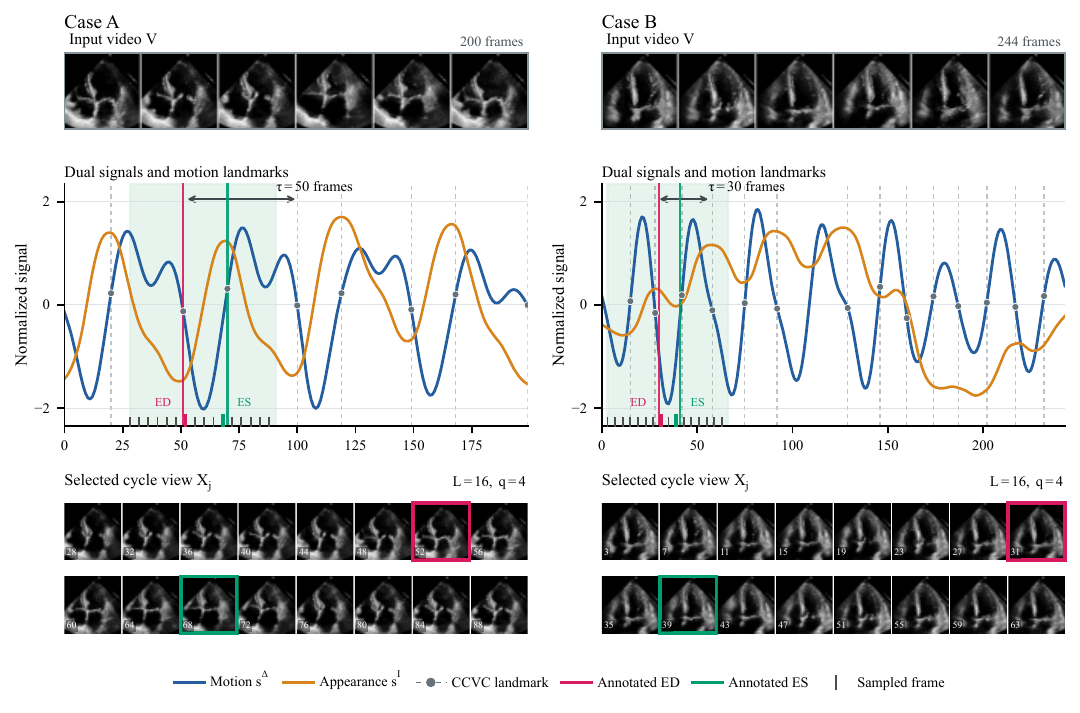}
    \caption{
    Visualization of CCVC signal extraction, motion landmark detection, and
    cycle-view construction.
    }
    \label{fig:ccvc_signals_cycle_views}
\end{figure}

\subsection{Zero-Shot Longitudinal LVEF Change Estimation}

To assess generalization to longitudinal changes in cardiac function, we
evaluate CyclePair-EF and representative competing methods on
MIMIC-IV-Echo~\cite{PhysioNet} without target-domain fine-tuning. The
comparison includes EchoPrime-FT~\cite{vukadinovic2024echoprime},
CoReEcho~\cite{maani2024coreecho},
EchoCardMAE~\cite{yang2025echocardmae}, and MCSDR~\cite{lv2026generative}. For each patient, we select a
baseline--follow-up pair separated by at least 30 days and define
$
\Delta\mathrm{EF}_i
=
\mathrm{EF}_i^{\mathrm{follow\text{-}up}}
-
\mathrm{EF}_i^{\mathrm{baseline}}.
$
As shown in Table~\ref{tab:longitudinal_deltaef}, CyclePair-EF achieves the
lowest MAE and RMSE and the highest $R^2$. These results suggest that explicitly modeling cardiac cycles and ventricular
volume changes supports generalization to longitudinal LVEF analysis.

\begin{table}[!t]
    \centering
    \small
    \begin{tabular}{lccc}
        \toprule
        Method
        & MAE $\downarrow$
        & RMSE $\downarrow$
        & $R^2 \uparrow$ \\
        \midrule
        EchoPrime-FT & 11.22 & 14.50 & 0.305 \\
        CoReEcho     & 11.27 & 14.65 & 0.291 \\
        MCSDR        & 11.97 & 16.06 & 0.147 \\
        EchoCardMAE  & 11.52 & 14.59 & 0.296 \\
        \midrule
        \rowcolor{rowhl} \textbf{CyclePair-EF (Ours)}
            & \textbf{11.12}
            & \textbf{14.21}
            & \textbf{0.333} \\
        \bottomrule
    \end{tabular}
    \caption{
        Zero-shot longitudinal $\Delta\mathrm{EF}$ estimation on
        MIMIC-IV-Echo dataset.}
    \label{tab:longitudinal_deltaef}
\end{table}

\begin{figure}[!t]
    \centering
    \includegraphics[width=0.88\textwidth]{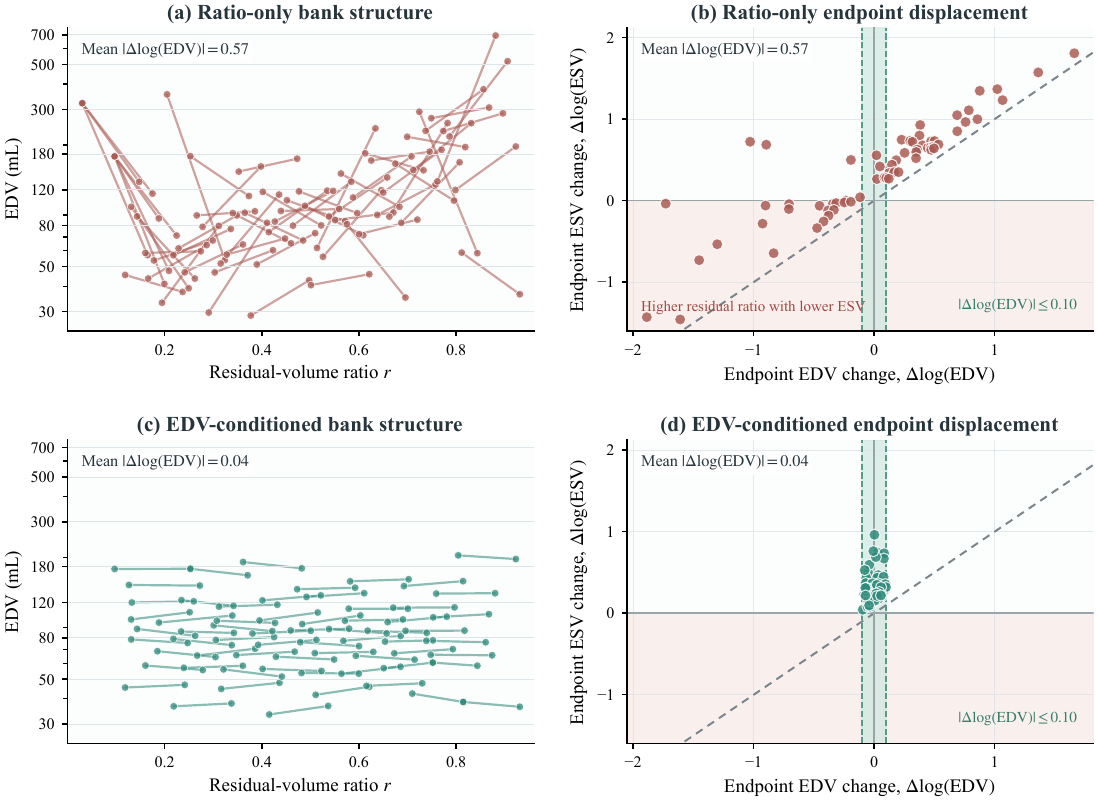}
    \caption{
    Endpoint geometry of prototype-pair banks.
    Panels (a) and (c) show the ratio-only and EDV-conditioned banks in the
    EDV--residual-ratio space, where each segment connects two real-case
    endpoints. Panels (b) and (d) represent the same pairs using their signed
    endpoint changes from $r^L$ to $r^R$. The green region denotes
    $|\Delta\log(\mathrm{EDV})|\leq0.10$, and the dashed diagonal corresponds
    to proportional EDV and ESV changes.
    }
    \label{fig:prototype_pair_bank_geometry}
\end{figure}

\section{Additional Visualizations}

\subsection{CCVC Signals and Cycle Views}

Figure~\ref{fig:ccvc_signals_cycle_views} visualizes CCVC on two videos with different durations and estimated cardiac
periods. Case A exhibits a clear periodic pattern with nearly uniform landmark
intervals, whereas Case B shows greater variation in signal shape and
landmark spacing, together with a shorter estimated period ($30$ vs.\
$50$ frames). Despite these differences, CCVC identifies recurrent motion
landmarks and constructs a cycle view covering the annotated ED--ES
transition in both cases.

\subsection{Prototype-Pair Bank Structure and Routing Behavior}

\paragraph{Prototype-Pair Bank Structure.}
Figure~\ref{fig:prototype_pair_bank_geometry} compares the ratio-only and
EDV-conditioned banks from two complementary perspectives. Panels (a) and
(c) show all prototype pairs in the EDV--residual-ratio space, with each
segment connecting two real-case endpoints ordered by $r^L<r^R$. Ratio-only
pairs frequently span widely separated EDV levels, whereas EDV-conditioned
pairs form approximately horizontal local axes distributed across EDV bins
and residual-ratio targets. Panels (b) and (d) represent the same pairs by
their endpoint changes in log-EDV and log-ESV. Since
$\Delta\log r=\Delta\log(\mathrm{ESV})-\Delta\log(\mathrm{EDV})$, the
diagonal corresponds to an unchanged residual ratio. The ratio-only bank has
a mean $|\Delta\log(\mathrm{EDV})|$ of $0.57$ and includes pairs with lower
absolute ESV despite a higher residual ratio. These axes therefore mix
ventricular-scale and residual-ratio changes and do not provide clean,
scale-comparable local regressors. In contrast, the EDV-conditioned bank
reduces the mean endpoint scale difference to $0.04$, with all pairs lying
within the prescribed compatibility region. Its pair axes consequently characterize residual-ratio changes between cases
of comparable ventricular scale, providing scale-compatible local references
for prototype-pair interpolation and routing.

\begin{figure}[!t]
    \centering
    \includegraphics[width=0.96\textwidth]{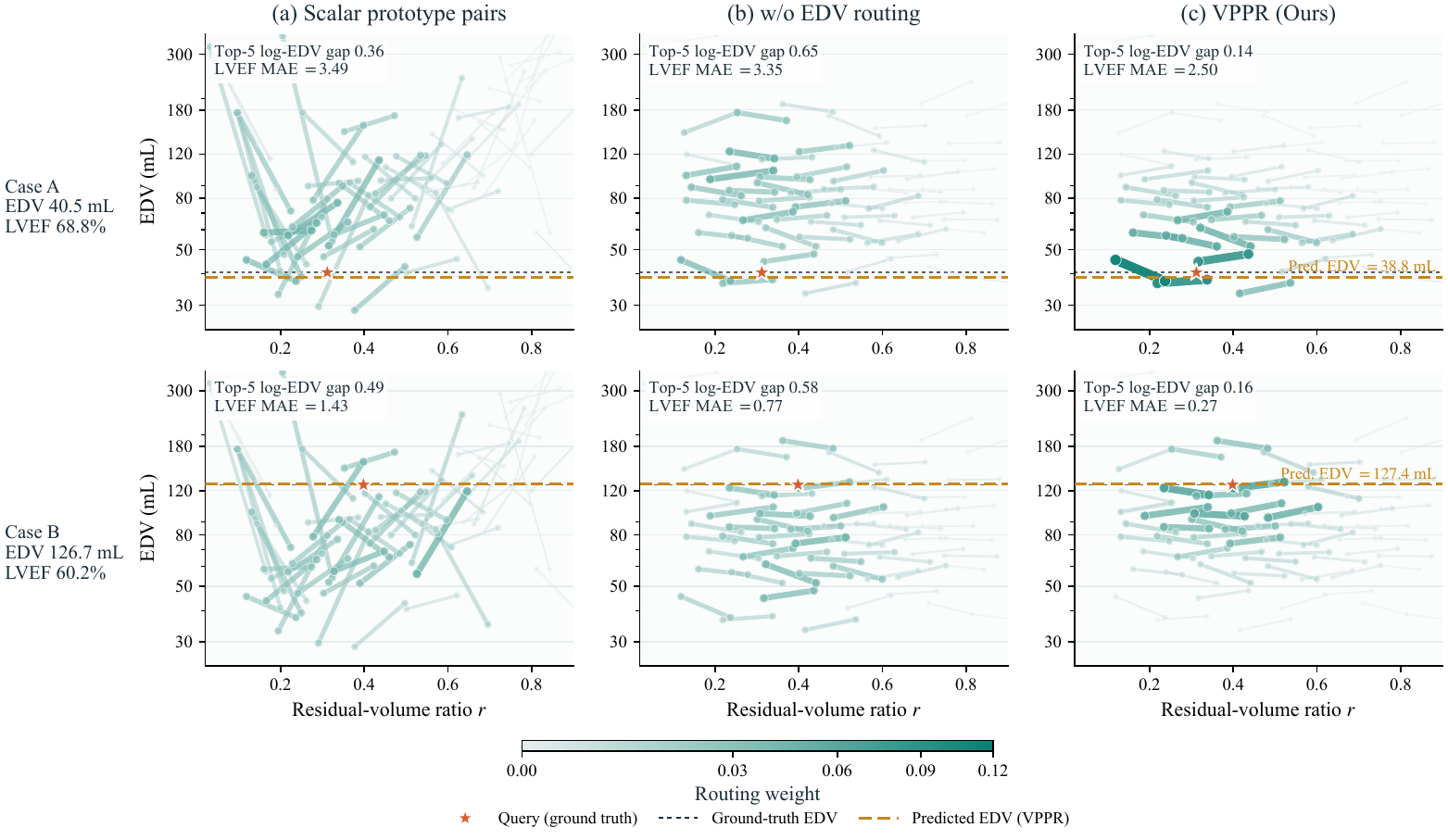}
    \caption{
    Comparison of query-specific prototype-pair routing.
    A low-EDV case (top) and a high-EDV case (bottom) are evaluated using scalar prototype pairs (left), the structured bank without EDV routing (middle), and VPPR (right). Darker pair axes
    denote larger routing weights. Stars indicate the query locations, and
    dashed horizontal lines indicate the ground-truth and predicted EDVs.
    }
    \label{fig:prototype_routing_comparison}
\end{figure}

\begin{figure}[!t]
    \centering
    \includegraphics[width=0.82\textwidth]{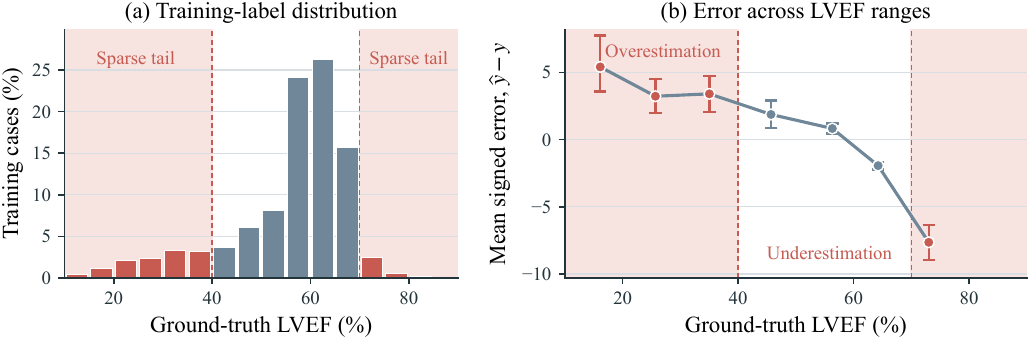}
    \caption{
    Prediction behavior across LVEF ranges.
    \textbf{(a)} Distribution of training LVEF values.
    \textbf{(b)} Mean signed prediction error across ground-truth LVEF
    intervals, with error bars indicating 95\% bootstrap confidence intervals.
    Positive values indicate LVEF overestimation, whereas negative values
    indicate underestimation. The error pattern reveals residual prediction
    bias toward the densely represented middle range.
    }
    \label{fig:lvef_range_error}
\end{figure}

\paragraph{EDV-Conditioned Routing Behavior.}
Figure~\ref{fig:prototype_routing_comparison} compares query-specific routing
for a low-EDV case and a high-EDV case. Darker pair axes denote larger routing
weights, while the star and horizontal dashed line indicate the query and its
ground-truth EDV, respectively. The Top-5 log-EDV gap measures the
routing-weighted scale discrepancy between the query and its five
highest-weight pairs. The scalar-pair baseline assigns substantial routing
mass to pairs with mismatched ventricular scales, producing Top-5 gaps of
$0.36$ and $0.49$. Although the structured bank is retained without EDV
routing, feature-only routing still favors scale-inconsistent pairs, increasing
the gaps to $0.65$ and $0.58$. In contrast, VPPR concentrates its routing
weights on pairs close to the predicted EDV, which closely matches the
ground-truth scale in both cases. This reduces the Top-5 gaps to $0.14$ and
$0.16$ and produces the lowest LVEF errors. These results show that the bank
provides scale-compatible local regressors while routing identifies those
most relevant to the query.

\section{Limitations and Future Work}

Although CyclePair-EF improves LVEF estimation in reduced-LVEF cases, VPPR is
primarily designed to reduce ventricular-scale mismatch rather than the
imbalance in the residual-volume-ratio distribution. Uniformly distributed
ratio targets provide structured bank coverage, but the pair endpoints must
still be selected from real training cases, leaving fewer and less diverse
anchors at extreme ratios. Moreover, prototype-pair interpolation is limited
by the available real cases, and soft aggregation may move predictions toward
the middle range when relevant evidence for tail queries is sparse. These
properties may account for the remaining overestimation at low LVEF and
underestimation at high LVEF shown in Fig.~\ref{fig:lvef_range_error}. 

Future work could further reduce prediction errors in sparsely represented
LVEF ranges by improving prototype-bank construction, learning objectives,
and routing. First, the fixed $S\times R$ bank could use an allocation
strategy based on sample density and prediction error, assigning more
real-case pairs to sparse residual-ratio regions within each EDV bin while
preserving EDV-compatible endpoints~\cite{yang2021delving,gong2022ranksim,dong2025improve}.
Second, imbalance-aware regression objectives such as Balanced
MSE~\cite{ren2022balanced} could reduce the dominance of cases from the most
frequently represented LVEF ranges during optimization. Finally,
incorporating uncertainty~\cite{wang2023variational} into routing could reduce the influence of
ambiguous local estimates and identify cases for which the prototype bank
provides insufficient evidence.

\end{document}